\documentclass[nopreprintline]{elsarticle}
\usepackage{graphicx}
\usepackage{natbib}
\usepackage{amsmath}
\usepackage{amssymb}
\usepackage{amsthm}
\usepackage{amsfonts}
\usepackage{multirow}
\usepackage{xcolor}
\usepackage{subcaption}
\usepackage{wrapfig}
\usepackage{booktabs}
\usepackage{nicefrac}
\usepackage{microtype}
\usepackage{float}
\usepackage{algorithm}
\usepackage{algorithmic}
\usepackage{hyperref}
\usepackage{url}
\usepackage{tikz}
\usetikzlibrary{arrows.meta,positioning,fit,backgrounds,calc}

\usepackage{amsmath,amsfonts,bm}

\def\eqref#1{equation~\ref{#1}}

\def\1{\bm{1}}

\DeclareMathAlphabet{\mathsfit}{\encodingdefault}{\sfdefault}{m}{sl}
\SetMathAlphabet{\mathsfit}{bold}{\encodingdefault}{\sfdefault}{bx}{n}

\definecolor{twin}{RGB}{218,230,245}
\definecolor{twnoise}{RGB}{235,225,250}
\definecolor{twmix}{RGB}{255,228,196}
\definecolor{twenc}{RGB}{198,228,216}
\definecolor{twlat}{RGB}{232,236,241}
\definecolor{twdec}{RGB}{250,210,214}
\definecolor{twink}{RGB}{48,61,75}
\definecolor{twacc}{RGB}{100,72,180}
\newtheorem{theorem}{Theorem}
\newtheorem{lemma}{Lemma}
\newtheorem{proposition}{Proposition}
\newtheorem{corollary}{Corollary}
\begin{document}
\begin{frontmatter}
\title{Time-Aware Wasserstein Autoencoders via the Noise Outsourcing Lemma}
\author{ Zhizheng Liang\corref{mycorrespondingauthor}}
\address{ School of Computer Science and Technology/School of Artificial Intelligence, China University of Mining and Technology}
\begin{abstract}
Wasserstein autoencoders (WAEs) combine reconstruction with aggregate-prior matching to learn
latent representations. We propose a time-aware Wasserstein autoencoder (TAWAE) that uses
auxiliary noise to parameterize the encoder and reconstructs clean data along a Gaussian
perturbation path. The reconstruction combines a branch without explicit time conditioning and
a time-conditioned branch; an MMD penalty regularizes the latter's latent code. A multi-step
sampler starts from Gaussian noise and repeatedly applies the reconstruction map. We analyze
its continuous limit and distributional error, including the bias that can remain when the
initial noise is held fixed. The model supports general nonnegative reconstruction costs and
conditioning on labels or metadata. A conditional version classifies inputs by comparing
label-dependent reconstruction costs. TAWAE achieves FIDs of 3.56 on CIFAR-10, 4.26 on
CelebA-64 and 2.94 on MNIST. The classifier improves on the compared generative classifier
on all three distribution shift benchmarks.
\end{abstract}
\end{frontmatter}

\section{Introduction}
\label{sec:intro}

Generative modeling has found widespread applications across many domains, including data
synthesis and downstream discriminative tasks. Its core objective is to learn models that can
generate synthetic samples closely matching the distribution of real-world data.
Classical generative frameworks include autoencoders \citep{article1} and, in particular,
variational autoencoders (VAEs) \citep{KingmaW13},
generative adversarial networks (GANs) \citep{goodfellow2014gan,AGGARWAL2021100004}, and
Wasserstein autoencoders (WAEs) \citep{tolstikhin2018wasserstein}. A standard VAE consists of an
encoder that maps high-dimensional inputs to a compact latent space and a decoder that
reconstructs data from latent representations. While GANs are capable of generating high-fidelity
samples, they often suffer from training instability \citep{arjovsky2017wgan}. In contrast, WAEs
use optimal transport to align the learned distribution with the true data
distribution during optimization.

Diffusion models \citep{sohldickstein2015deep,NEURIPS2020_4c5bcfec} excel at generating
high-fidelity realistic data and can produce synthetic samples that closely match the original data
distribution. As a classic framework, denoising diffusion probabilistic models (DDPMs)
\citep{NEURIPS2020_4c5bcfec} formulate sample generation as a Markov chain implemented via the
reverse diffusion process. The original DDPM study found noise prediction effective under its training setup;
clean-data and velocity prediction provide alternative parameterizations. Unlike DDPMs, flow matching \citep{lipman2023flow} learns conditional
vector fields along the trajectory from pure noise to target data and performs iterative refinement
on samples using the estimated fields.

In conventional WAEs, synthetic samples are generated by sampling a latent variable $z$ from a
prior (reference distribution) $P_r$ and then decoding the sampled latent vector. Existing work
shows that the discrepancy between the aggregate latent distribution $Q_Z$ and the prior
$P_r$ significantly degrades the quality of generated samples
\citep{tolstikhin2018wasserstein,10.5555/3540261.3540298}. We study an alternative sampling procedure in which a time-aware encoder and decoder
jointly reconstruct clean data from perturbed inputs. TAWAE minimizes an expected reconstruction
cost and regularizes one branch of its latent representation. Its sampler starts from Gaussian
noise and feeds reconstructed samples back through the network. This procedure avoids drawing
the full latent code from a prescribed prior, but requires a separate analysis of sampling error.
The model also accepts conditional information and yields a classifier based on reconstruction
cost. Our contributions are as follows.
\begin{itemize}
	\setlength{\itemsep}{1pt}
	\item We construct a time-aware reconstruction model with two encoder--decoder branches,
motivated by an auxiliary-noise representation of encoder kernels. We distinguish the
unrestricted WAE representation from the implemented branch-regularized objective.
\item We analyze a damped-noise sampler, deriving its continuous limit and a distributional
error bound. The Gaussian case shows why fixed-noise sampling can remain biased as the grid is refined.
\item We evaluate image generation and label-conditioned reconstruction classification,
including ablations of reconstruction costs, encoder branches and attribute conditioning.
\end{itemize}

\section{Related Work}
\label{sec:related}

\paragraph{Autoencoders and optimal transport.}
VAEs \citep{KingmaW13} are trained by maximizing the evidence lower bound (ELBO). A possible
difficulty in this family is the mismatch between the aggregate posterior and the prior, which
motivates richer priors \citep{10.5555/3540261.3540298} and deterministic alternatives such as
regularized autoencoders \citep{Ghosh2020From}. WAEs \citep{tolstikhin2018wasserstein} instead build
on optimal transport: they minimize a transport cost between the data and model distributions and
penalize the divergence between the aggregate latent distribution and the prior, either
adversarially in the spirit of Wasserstein GANs \citep{arjovsky2017wgan} or with the maximum mean
discrepancy (MMD) \citep{gretton2012kernel,10.5555/3454287.3454869}. We use an auxiliary-noise
representation of the encoder kernel, which avoids imposing a Gaussian form at the probabilistic
level; the implemented network still restricts the encoder family.

\paragraph{Diffusion and flow-based generative models.}
Diffusion models \citep{sohldickstein2015deep,NEURIPS2020_4c5bcfec} add Gaussian noise to clean data
in a forward process and learn a reverse denoising process; the continuous-time view casts both as
stochastic differential equations (SDEs) \citep{song2021scoresde,NEURIPS2023_76c6f9f2}. Sampling cost
has been attacked by denoising diffusion implicit models (DDIMs) \citep{song2021denoising}, which
drop the Markovian assumption, and by consistency models
\citep{pmlr-v202-song23a,song2024improved,geng2025consistency}, which support generation with one or a few network evaluations rather than requiring the full diffusion loop
; cold diffusion \citep{NEURIPS2023_80fe51a7} replaces Gaussian corruption by arbitrary
degradations, and the design space itself has been studied empirically \citep{karras2022edm} and
theoretically \citep{10.5555/3737916.3738526}. Flow matching (FM) \citep{lipman2023flow} and its
variants \citep{liu2023rectified,albergo2023stochastic,tong2024improving} integrate a learned
velocity field along a probability path. A related line couples autoencoders with diffusion,
either by running diffusion in a compressed space \citep{rombach2022ldm,vahdat2021lsgm}, by learning
a semantic representation next to a diffusion decoder \citep{preechakul2022diffae}, or through
metric-driven and dual-output objectives \citep{10.24963/ijcai.2024/64,9880083}; these approaches couple representation learning with generative sampling in different ways.
TAWAE uses both encoder and decoder branches during generation. It adopts a time-dependent perturbation path: the interpolation $x_t=(1-t)^s x+t^s U\epsilon$ defines a trajectory from noise to data, but
training minimizes a transport cost to clean data rather than a noise-prediction or
velocity-regression objective, and sampling uses an explicit reconstruction recurrence. As shown below, one setting of this
recurrence coincides with an Euler discretization of a probability-flow ordinary differential equation (ODE).

\paragraph{Noise outsourcing and diffusion models as classifiers.}
Conditional distributions have been modeled through the noise-outsourcing lemma by
matching joint distributions with the Wasserstein distance \citep{Liu2021WassersteinGL};
a unified formulation for conditional modeling and regression follows from the same lemma
\citep{Zhou03072023}. Noise outsourcing
turns a conditional distribution into a deterministic function of the conditioning variable and
independent noise, in the spirit of the reparameterization used by normalizing flows
\citep{rezende2015flows} but without requiring invertibility; we extend it with a second auxiliary
variable, the time variable $t$, which is what allows a single encoder to serve both representation
learning and multi-step generation. On the discriminative side, diffusion classifiers
\citep{li2023your} score each candidate label by its reconstruction error, and some generative classifiers
can reduce reliance on shortcut features \citep{ICLR2025_28a80012}, which makes them
attractive under subpopulation shifts \citep{sagawa2020distributionally}; further studies cover
compositional tasks \citep{jeong2025diffusion}, corrupted inputs \citep{chen2024diffusion}, few-shot
adaptation \citep{He2023DiscffusionDD} and zero-shot classification with a pretrained visual encoder
\citep{Qi2024ASA}. Our Wasserstein classifier follows this decision rule but scores candidates with a
general transport cost on reconstructed clean data, so it inherits the cost flexibility of the TAWAE
objective.

\section{Preliminaries}
\label{sec:prelim}

\paragraph{Notation}
Uppercase letters such as $X$ and $Z$ denote random vectors, and the corresponding lowercase
letters $x$ and $z$ denote their realizations. We write $P_X$ for the data law, $P_r$ for the
latent prior, $Q(\mathrm{d}z\mid x)$ for an encoder kernel, and
$Q_Z(\mathrm{d}z)=\int Q(\mathrm{d}z\mid x)P_X(\mathrm{d}x)$ for the aggregate latent distribution.
We use \emph{law} and \emph{distribution} interchangeably; these laws need not have densities. We write $\mathcal{X}\subseteq\mathbb{R}^{d_x}$ for the data
space and $\mathcal{Z}\subseteq\mathbb{R}^{d_z}$ for the latent space, and reserve $d(\cdot,\cdot)$
for the transport cost. Matrices are written in uppercase, for
example the mixing matrix $U\in\mathbb{R}^{d_x\times m}$ and the identity matrix
$I_m\in\mathbb{R}^{m\times m}$, where $m$ is the dimension of the auxiliary Gaussian noise;
$\|\cdot\|$ denotes the Euclidean norm. Calligraphic letters denote
either spaces or distribution families, for example $\mathcal{N}(0,I_m)$ for the standard Gaussian
distribution and $\mathcal{U}(0,1)$ for the uniform distribution on $[0,1]$.

\paragraph{Maximum mean discrepancy (MMD).}
Let $k:\mathcal{Z}\times\mathcal{Z}\rightarrow\mathbb{R}$ be a characteristic kernel on the latent
space $\mathcal{Z}$. For such a kernel, the MMD between $P_r$ and $Q_Z$ is
\begin{align}\label{eq:mmd}
	\operatorname{MMD}_k(P_r,Q_Z)
	=\left\|\int k(z,\cdot)\,P_r(\mathrm{d}z)
	-\int k(z,\cdot)\,Q_Z(\mathrm{d}z)\right\|_{\mathcal{H}_k},
\end{align}
where $\|\cdot\|_{\mathcal{H}_k}$ denotes the norm in the reproducing-kernel Hilbert space (RKHS)
$\mathcal{H}_k$ induced by $k$. For characteristic kernels, MMD is a valid metric on the space of
probability distributions \citep{gretton2012kernel}. Its square admits an unbiased
U-statistic estimator from independent samples; its finite-sample behavior depends on the
kernel and the distributions.

\paragraph{Wasserstein autoencoders (WAEs).}
WAEs \citep{tolstikhin2018wasserstein} are latent variable models for data generation. They generate
samples through a two-step pipeline: first, a latent sample $z$ is drawn from the prior
$P_r$ in the latent space; second, the decoder, a nonlinear map
$g:\mathcal{Z}\rightarrow\mathcal{X}$, maps $z$ back to the original data space. When the decoder is
deterministic, so that $p(x\mid z)=\delta_{g(z)}(x)$, the induced model distribution is
$P_g=g_\#P_r$, where $g_\#$ denotes the pushforward of a measure. The following theorem
\citep{tolstikhin2018wasserstein} establishes the connection between optimal transport and WAEs.

\begin{theorem}\label{thm:wae}
	Let $\mathcal{X}$ and $\mathcal{Z}$ be standard Borel spaces, let
	$d:\mathcal{X}\times\mathcal{X}\rightarrow[0,\infty)$ be measurable, and let
	the decoder be deterministic. For any measurable map
	$g:\mathcal{Z}\rightarrow\mathcal{X}$, one has
	\begin{align}\label{eq1}
		\inf_{\pi\in\Pi(P_X,P_g)}\int d(x,y)\,\pi(\mathrm{d}x,\mathrm{d}y)
		=\inf_{Q:\,Q_Z=P_r}\int d(x,g(z))\,P_X(\mathrm{d}x)Q(\mathrm{d}z\mid x),
	\end{align}
	where $\Pi(P_X,P_g)$ is the set of couplings with marginals $P_X$ and $P_g$.
\end{theorem}

Theorem~\ref{thm:wae} shows that optimizing an encoder kernel is an alternative to
searching over couplings directly. Replacing the constraint $Q_Z=P_r$ with a penalty gives
the regularized WAE training objective \citep{tolstikhin2018wasserstein},
\begin{align}\label{eq2}
	\mathcal{J}_{\mathrm{WAE}}(g)
	=\inf_Q\left\{\int d(x,g(z))\,P_X(\mathrm{d}x)Q(\mathrm{d}z\mid x)
	+\lambda D(Q_Z,P_r)\right\},
\end{align}
where $D(\cdot,\cdot)$ is a divergence, i.e., a nonnegative discrepancy between probability measures and $\lambda\ge0$
controls the regularization strength. For finite $\lambda$, Eq.~(\ref{eq2}) is a relaxed objective,
not an identity for the optimal transport cost in Eq.~(\ref{eq1}).
Deep neural networks can parameterize an encoder sampler and the decoder $g$.

\section{Time-Aware Wasserstein Autoencoders}
\label{sec:method}

TAWAE combines a Gaussian perturbation path with a reconstruction model conditioned on time.
We first describe the encoder representation and architecture, then analyze sampling and introduce
the conditional classifier.

\subsection{The Proposed Model}
\label{sec:model}

The WAE formulation permits general encoder kernels, including deterministic and non-Gaussian
ones. A Gaussian stochastic encoder is an implementation choice rather than a requirement.
We instead represent an encoder kernel by a measurable function of the input and independent
auxiliary noise. The following version of the noise-outsourcing lemma includes a uniform
variable that we later use as a time coordinate.
\begin{theorem}\label{thm:outsourcing}
	Let $(X,Z)$ take values in the standard Borel spaces $\mathcal{X}\times\mathcal{Z}$. For every
	integer $m\ge1$, there exist a Gaussian vector $\epsilon\sim
	\mathcal{N}(0, I_m)$ and an independent uniform variable $t \sim \mathcal{U}(0,1)$, with $(\epsilon,t)$ independent
	of $X$, and a Borel measurable function $f: \mathbb{R}^m\times [0,1]\times \mathcal{X}\rightarrow
	\mathcal{Z}$ such that $(X,Z)$ and $(X, f(\epsilon, t, X))$ have the same probability distribution.
	Namely, $f(\cdot,\cdot,x)_\#(\mathcal{N}(0,I_m)\otimes\mathcal{U}(0,1))$ is a version of
	the conditional law of $Z$ given $X=x$, for $P_X$-almost every $x$.
\end{theorem}

The proof is given in ~\ref{app:proofs} and builds on the noise-outsourcing lemma
\citep{Zhou03072023}. The theorem shows that an encoder kernel can be represented by a deterministic function of
auxiliary Gaussian and uniform noise, where $\epsilon$ and $t$ are independent of the input $x$ and
are cheap to sample. This existence result concerns unrestricted Borel maps; it does not establish
that the neural architecture below represents every conditional law.

Although we use two auxiliary variables in $f(\cdot)$, additional ones can be incorporated depending
on practical requirements, and the Gaussian and uniform distributions can be replaced with
alternatives: atomless standard Borel probability spaces are isomorphic modulo null sets through a
measure-preserving measurable map, so the noise laws in Theorem~\ref{thm:outsourcing} can be exchanged for any
atomless laws without affecting the conclusion.

Theorem~\ref{thm:outsourcing} gives an unrestricted representation of encoder kernels within the
WAE framework. It motivates the following abstract optimization model:
\begin{align}\label{eq3}
	\inf_{f,g}\mathcal{L}(f,g),\qquad
	\mathcal{L}(f,g)
	=\mathbb{E}_{X,\epsilon,t}\!\left[d\bigl(X,g(f(\epsilon,t,X))\bigr)\right]
	+\lambda D(Q_{f,Z},P_r),
\end{align}
Here $X\sim P_X$, $\epsilon\sim\mathcal{N}(0,I_m)$ and $t\sim\mathcal{U}(0,1)$ are independent,
and $Q_{f,Z}=\mathcal{L}(f(\epsilon,t,X))$ is the aggregate latent distribution. For a fixed $g$, the
infimum over all measurable $f$ equals Eq.~(\ref{eq2}) by Theorem~\ref{thm:outsourcing}.
Restricting $f$ to a neural architecture can increase this infimum.
In particular, the architecture below observes $(x_t,t)$ rather than the full tuple
$(x,\epsilon,t)$. Since the map $(x,\epsilon,t)\mapsto(x_t,t)$ is generally not injective,
Theorem~\ref{thm:outsourcing} does not imply that this architecture can realize every encoder
kernel or retain the unrestricted equivalence in Eq.~(\ref{eq2}).
Specifically, we treat $t$ as a time variable, which motivates the name time-aware Wasserstein
autoencoder. In addition, $d(\cdot, \cdot)$ denotes a general nonnegative transport cost. This enables
the model to accommodate a family of losses, including the power-$p$ loss (which covers the squared
loss and the $\ell_1$ norm), the Cauchy loss and the pseudo-Huber loss, yielding a unified formulation
that generalizes beyond the conventional squared loss; a comparison of these costs is reported in
~\ref{app:extra}.
The encoder and decoder architectures can be chosen independently of the transport cost.
The dimensions of $x$ and $\epsilon$ may differ.
Compared with an explicit parametric kernel, the encoder samples a latent code by evaluating
$f(\epsilon,t,x)$ after drawing $t$ and $\epsilon$. Its conditional law need not be Gaussian.

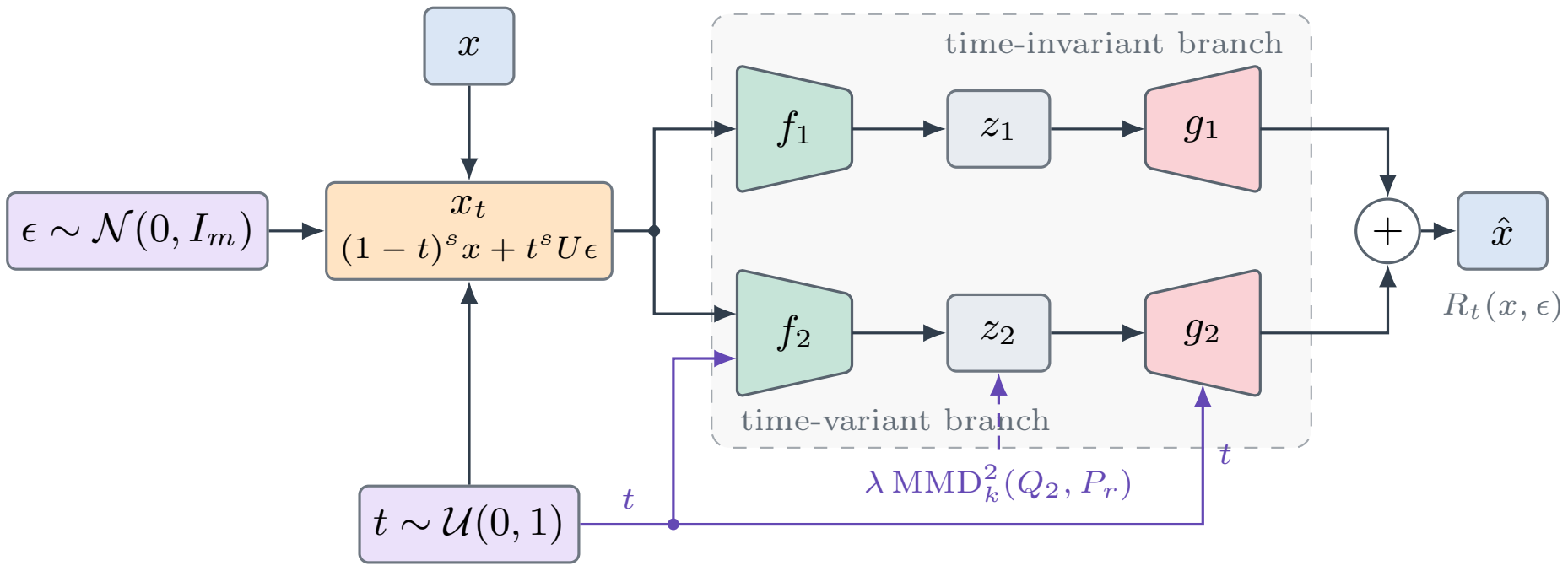
\begin{figure}[t]
	\centering
	\begin{tikzpicture}[x=1cm,y=1cm,font=\small,
		flow/.style={-{Latex[length=1.8mm,width=1.4mm]},line width=.6pt,draw=twink},
		tflow/.style={flow,draw=twacc},
		reg/.style={-{Latex[length=1.8mm,width=1.4mm]},line width=.6pt,draw=twacc,densely dashed},
		box/.style={rounded corners=2pt,draw=twink!70,line width=.6pt,minimum height=.6cm,
			inner sep=3pt,align=center},
		lat/.style={box,fill=twlat,minimum width=.8cm},
		lbl/.style={font=\scriptsize,text=twink!75},
		module/.style={draw=twink!80,line width=.6pt,rounded corners=1.5pt}]
		\node[box,fill=twin,minimum width=.7cm] (x) at (2.95,1.45) {$x$};
		\node[box,fill=twnoise] (eps) at (.35,0) {$\epsilon\sim\mathcal N(0,I_m)$};
		\node[box,fill=twmix] (xt) at (2.95,0)
			{$x_t$\\[-1pt]{\scriptsize$(1-t)^s x+t^s U\epsilon$}};
		\node[box,fill=twnoise] (t) at (2.95,-2.3) {$t\sim\mathcal U(0,1)$};
		\draw[flow] (x.south) -- (xt.north);
		\draw[flow] (eps.east) -- (xt.west);
		\draw[flow] (t.north) -- (xt.south);
		\begin{scope}[on background layer]
			\draw[rounded corners=4pt,dashed,draw=twink!45,fill=gray!6]
				(4.85,-1.7) rectangle (9.55,1.7);
		\end{scope}
		\node[lbl,anchor=east] at (9.45,1.48) {time-invariant branch};
		\node[lbl,anchor=west] at (4.95,-1.48) {time-variant branch};
		\foreach \y/\i in {.8/1,-.8/2}{
			\draw[module,fill=twenc] (5.05,\y-.5) -- (5.95,\y-.3) -- (5.95,\y+.3)
				-- (5.05,\y+.5) -- cycle;
			\draw[module,fill=twdec] (8.25,\y-.3) -- (9.15,\y-.5) -- (9.15,\y+.5)
				-- (8.25,\y+.3) -- cycle;
		}
		\node at (5.5,.8) {$f_1$};
		\node at (5.5,-.8) {$f_2$};
		\node at (8.7,.8) {$g_1$};
		\node at (8.7,-.8) {$g_2$};
		\node[lat] (z1) at (7.1,.8) {$z_1$};
		\node[lat] (z2) at (7.1,-.8) {$z_2$};
		\draw[line width=.6pt,draw=twink] (xt.east) -- (4.4,0);
		\fill[twink] (4.4,0) circle (1.3pt);
		\draw[flow] (4.4,0) |- (5.05,.8);
		\draw[flow] (4.4,0) |- (5.05,-.65);
		\draw[line width=.6pt,draw=twacc] (t.east) -- (4.55,-2.3);
		\fill[twacc] (4.55,-2.3) circle (1.3pt);
		\draw[tflow] (4.55,-2.3) |- (5.05,-1.0);
		\draw[tflow] (4.55,-2.3) -- (8.7,-2.3) -- (8.7,-1.2);
		\node[font=\scriptsize,text=twacc,above] at (4.2,-2.3) {$t$};
		\node[font=\scriptsize,text=twacc,right] at (8.7,-1.75) {$t$};
		\draw[flow] (5.95,.8) -- (z1.west);
		\draw[flow] (z1.east) -- (8.25,.8);
		\draw[flow] (5.95,-.8) -- (z2.west);
		\draw[flow] (z2.east) -- (8.25,-.8);
		\node[font=\scriptsize,text=twacc] (mmd) at (7.1,-1.98)
			{$\lambda\,\mathrm{MMD}_k^2(Q_2,P_r)$};
		\draw[reg] (mmd.north) -- (z2.south);
		\node[draw=twink!80,line width=.6pt,circle,fill=white,minimum size=.5cm,
			inner sep=0pt] (sum) at (10.15,0) {$+$};
		\draw[flow] (9.15,.8) -| (sum.north);
		\draw[flow] (9.15,-.8) -| (sum.south);
		\node[box,fill=twin,minimum width=.7cm] (out) at (11.05,0) {$\hat x$};
		\draw[flow] (sum.east) -- (out.west);
		\node[lbl,below=1pt of out] {$R_t(x,\epsilon)$};
	\end{tikzpicture}
	\caption{The TAWAE framework. The perturbed input $x_t=(1-t)^sx+t^sU\epsilon$ of
		Eq.~(\ref{eq:path}) is fed to a time-invariant branch $g_1\circ f_1$ and a time-variant
		branch $g_2\circ f_2$, where $t$ is also injected into both $f_2$ and $g_2$. The branch outputs are summed to
		give the reconstruction $\hat x=R_t(x,\epsilon)$ of the clean sample $x$ in
		Eq.~(\ref{eq4}). The MMD penalty is applied to the time-variant latent code $z_2$ only.}
	\label{fig:framework}
\end{figure}

Since the encoder takes $\epsilon$, $t$, and $x$ as inputs, these variables must be combined into a
compact representation. One common strategy concatenates their expanded forms along a designated
dimension (e.g., the channel dimension), but this fails to establish an explicit trajectory
from $\epsilon$ to $x$; another adds appropriately scaled $t$ and $\epsilon$ to $x$. To model the
trajectory from $\epsilon$ to $x$ explicitly, we define
\begin{align}\label{eq:path}
	x_t = (1-t)^s x + t^s U\epsilon,
\end{align}
where $s>0$ is a trajectory exponent and $U\in\mathbb{R}^{d_x\times m}$ is a learnable or
user-specified matrix. Since $x$ and $\epsilon$ typically have different dimensions, the matrix $U$
is introduced to ensure that $U\epsilon$ has the same ambient dimension as $x$; intermediate
$x_t$ need not lie in $\mathcal{X}$. If $x$
and $\epsilon$ share the same dimension, $U$ can be the identity matrix, so we do not need to define
$U$ explicitly. The variable $x_t$ can also be regarded as the combination of a multiplicative
perturbation and an additive perturbation. Values $s\neq 1$ generally yield curved trajectories connecting
$U\epsilon$ and $x$, whereas flow matching methods conventionally use the straight-line trajectory
obtained at $s=1$ \citep{lipman2023flow,liu2023rectified}. We supply $t$ explicitly to one encoder--decoder branch and omit explicit time conditioning
from the other. Both branches receive $x_t$, so both can vary with time through their input.
Motivated by
this separation, we parameterize the reconstruction map as
\begin{align}\label{eq4}
	R_t(x,\epsilon):=g_1(f_1(x_t))+g_2(f_2(x_t,t),t),
\end{align}
where $x_t$ is given by Eq.~(\ref{eq:path}). Figure~\ref{fig:framework} illustrates the overall
TAWAE framework. The first branch $g_1\circ f_1$ receives only $x_t$, whereas the second branch also receives $t$.
We call these the time-invariant and time-variant branches to distinguish their conditioning;
the architecture does not guarantee time-invariant features or an identifiable separation of
information between the branches. Their outputs are added to reconstruct $x$.
Under this decomposition the encoder produces the time-invariant and time-variant latent codes $z_1=f_1(x_t)$ and $z_2=f_2(x_t,t)$, and the decoder
is $g(z_1,z_2;t)=g_1(z_1)+g_2(z_2,t)$. In the implemented objective, the divergence acts on the
time-variant branch only: $Q_{f,Z}=Q_2:=\mathcal{L}(z_2)$, while $z_1$ is unregularized.
Consequently, Theorem~\ref{thm:wae} does not identify this branch-regularized loss with an
optimal transport distance, since the full code $(z_1,z_2)$ is not prior-constrained.

For $n$ sampled data points $x_i$ ($i=1,\dots,n$), the implemented branch-regularized
empirical objective is
\begin{align}\label{eq33}
	\widehat{\mathcal{L}}(f,g)=
	\frac{1}{n\bar n\hat n}\sum_{i=1}^{n}\sum_{j=1}^{\bar n}\sum_{\ell=1}^{\hat n}
	d\bigl(x_i,R_{t_{ij}}(x_i,\epsilon_{i\ell})\bigr)
	+\lambda\widehat D(\widehat Q_2,\widehat P_r),
\end{align}
where $\bar{n}$ time samples $t_{ij}\sim\mathcal{U}(0,1)$ and $\hat{n}$ noise samples
$\epsilon_{i\ell}\sim\mathcal{N}(0,I_m)$ are drawn independently for each $x_i$;
$\widehat Q_2$ is the empirical law of the sampled latent codes $z_2$, and $\widehat P_r$ uses
independent prior draws. The term $\widehat D$ estimates the chosen divergence. In practice,
we set $\bar{n}=\hat{n}=1$, since the
model is trained on minibatches.
\subsection{Multi-step Inference}
\label{sec:inference}

At $t=1$, Eq.~(\ref{eq:path}) gives $x_1=U\epsilon$, so the initial reconstruction
$R_1(x,\epsilon)$ is independent of $x$. We write $H_t$ for the \emph{denoiser}, the trained map with
$R_t(x,\epsilon)=H_t(x_t)$, and call $H_t=m_t$, where $m_t(u)=\mathbb{E}[X\mid X_t=u]$ is the
posterior mean, the \emph{ideal denoiser}; for it, $H_1(U\epsilon)=\mathbb{E}X$.
Algorithm~\ref{alg:damped} and the theory below specialize to $m=d_x$ and $U=I_{d_x}$,
so the noise state and data estimates have the same dimension. The general path in
Eq.~(\ref{eq:path}) remains available for training with other choices of $U$.
Algorithm~\ref{alg:damped} starts from this estimate and updates a noise state after each
reconstruction. The parameter $\beta$ controls how strongly this noise state is corrected toward the
\emph{implied noise} $(u-a_tH_t(u))/b_t$, the noise consistent with an input $u$ and its reconstruction.
Theorem~\ref{thm:beta-flow} gives its continuous-time limit for arbitrary $\beta$, with the
\emph{fixed-noise sampler} ($\beta=0$, which reuses the initial noise at every step) as
Corollary~\ref{cor:fixed-point}; Theorem~\ref{thm:algorithm-bound} bounds
its distributional error, and Proposition~\ref{prop:gauss-beta} works out the Gaussian case.

\begin{algorithm}[t]
	\caption{Damped-noise correction sampling}
	\label{alg:damped}
	\begin{algorithmic}[1]
		\STATE {\bfseries Input:} denoiser $H_t$, trajectory exponent $s>0$, sampling steps $v\ge1$, damping $\beta\in[0,1]$, times $1=t_0>t_1>\cdots>t_v>0$
		\STATE For $i=0,\ldots,v$, set $a_i\leftarrow(1-t_i)^s$, $b_i\leftarrow t_i^s$, $\kappa_i\leftarrow a_i/b_i$
		\STATE Sample $\epsilon\sim\mathcal N(0,I_{d_x})$; $e_0\leftarrow\epsilon$; $x_0\leftarrow H_1(\epsilon)$
		\FOR{$i=1$ {\bfseries to} $v$}
		\STATE $u_i\leftarrow a_i x_{i-1}+b_i e_{i-1}$
		\STATE $x_i\leftarrow H_{t_i}(u_i)$
		\STATE $e_i\leftarrow e_{i-1}-\beta\kappa_i(x_i-x_{i-1})$
		\ENDFOR
		\STATE {\bfseries Output:} sample $x_v$
	\end{algorithmic}
\end{algorithm}

Unlike a standard WAE decoder, our model directly estimates clean data through both encoders
and decoders. The initial estimate at $t=1$ uses a single network evaluation and is often of low
quality. Algorithm~\ref{alg:damped} refines it on a decreasing-time grid. Its number of function evaluations (NFE), i.e., of network calls during sampling, is $v+1$;
the last update of $e_v$ does not affect the output. At $\beta=0$,
the initial noise is reused at every step. At $\beta=1$, the updated noise state equals the
implied noise of the latest input, giving the data-prediction Euler update used by DDIM.
For other $\beta$, Eq.~(\ref{eq:w-scheme}) in Section~\ref{sec:theory} quantifies the remaining defect.
A grid uniform in $\log\kappa$ can be used when $s<1$; the endpoint $\kappa_0=0$ is
included separately.

\subsection{Theoretical Analysis}
\label{sec:theory}

The auxiliary-noise representation clarifies the scope of the WAE objective. Let
$Q_f(\mathrm{d}z\mid x)=\mathcal{L}(f(\epsilon,t,x))$ and let $Q_{f,Z}$ be its aggregate.
For an unrestricted encoder and a fixed decoder, Theorem~\ref{thm:outsourcing} gives
\begin{align}\label{eq:representation-equivalence}
\inf_{f\,\mathrm{Borel}}
\left\{\mathbb{E}\,d\bigl(X,g(f(\epsilon,t,X))\bigr)
+\lambda D(Q_{f,Z},P_r)\right\}
=\mathcal{J}_{\mathrm{WAE}}(g).
\end{align}
Indeed, each $f$ defines an encoder kernel, and the theorem realizes every encoder kernel
up to $P_X$-null sets. This equality concerns the abstract parameterization in
Eq.~(\ref{eq3}); a prescribed neural architecture and the branch-specific penalty in
Eq.~(\ref{eq4}) need not satisfy it.

The reconstruction term also has a direct transport interpretation that does not require
latent-prior matching. Let $\widehat X=R_t(X,\epsilon)$ under independent
$X\sim P_X$, $t\sim\mathcal{U}(0,1)$ and $\epsilon\sim\mathcal{N}(0,I_m)$, and write
$P_R=\mathcal{L}(\widehat X)$. The pair $(X,\widehat X)$ is a coupling, hence
\begin{align}\label{eq:reconstruction-bound}
\mathcal{T}_d(P_X,P_R)
:=\inf_{\pi\in\Pi(P_X,P_R)}\int d(x,y)\,\pi(\mathrm{d}x,\mathrm{d}y)
\leq\mathbb{E}\,d(X,\widehat X).
\end{align}
This bound is on reconstructions with real $X$ as input. It does not directly bound the
distribution produced by Algorithm~\ref{alg:damped}, which starts from noise and feeds back
its own estimates. For $d(x,y)=\|x-y\|$, $\mathcal{T}_d$ is the 1-Wasserstein distance $W_1$ when
the first moments exist; for a general cost we retain the notation $\mathcal{T}_d$.

\paragraph{Ideal denoiser and the trajectory.}
The denoiser is $H_t(u)=g_1(f_1(u))+g_2(f_2(u,t),t)$, so that $R_t(x,\epsilon)=H_t(a_tx+b_tU\epsilon)$ with
$a_t=(1-t)^s$ and $b_t=t^s$. For the analysis we take $U=I$, as in our experiments, and set
$\kappa_t=a_t/b_t=((1-t)/t)^s$, which increases from $0$ at $t=1$ to $\infty$ as $t\to0$; the
inverse is $t=(1+\kappa^{1/s})^{-1}$. In the rescaled coordinate $\bar u=u/b_t$ one has
$X_t/b_t=\kappa_tX+\epsilon$ with $X_t=a_tX+b_t\epsilon$, which is linear in $\kappa$, and we write
$F_\kappa(\bar u)=H_t(b_t\bar u)$. For the squared cost, finite second moments and $\lambda=0$, the population minimizer
of the reconstruction term at time $t$ is the ideal denoiser $m_t(u)=\mathbb{E}[X\mid X_t=u]$.
Other costs and the MMD penalty move the trained map away from $m_t$; we account for this through
a network error below. By Tweedie's formula,
$\nabla_um_t(u)=a_tb_t^{-2}\operatorname{Cov}(X\mid X_t=u)$, so for $H_t=m_t$ the one-step
sensitivity is $\rho_t=\kappa_t\|\nabla F_{\kappa_t}\|=\kappa_t^2\|\operatorname{Cov}(X\mid X_t=u)\|$.
For Gaussian data $X\sim\mathcal{N}(\mu,\sigma^2I)$ one has
$\rho_t=\sigma^2\kappa_t^2/(1+\sigma^2\kappa_t^2)\to1$ as $t\to0$, and between separated modes
$\rho_t$ can exceed one, so a uniform contraction factor along the whole schedule is not available
in general. The probability-flow ODE $\mathrm d\bar u/\mathrm d\kappa=m_t(b_t\bar u)$ with
$\bar u(0)=\epsilon\sim\mathcal{N}(0,I)$ transports $\mathcal{N}(0,I)$ to
$\operatorname{Law}(X_t/b_t)$ for every $t$ whenever it is well posed
\citep{lipman2023flow,liu2023rectified}; its Euler scheme on a $\kappa$ grid is the
data-prediction form of DDIM \citep{song2021denoising}.

\paragraph{Discrete representation and continuous limit.}
Write $t_0=1$, $\kappa_i=\kappa_{t_i}$, $\Delta\kappa_i=\kappa_i-\kappa_{i-1}>0$ and
$F_i=F_{\kappa_i}$. Step $i$ of Algorithm~\ref{alg:damped} evaluates $x_i=F_i(\bar u_i)$ at the
rescaled input $\bar u_i=\kappa_ix_{i-1}+e_{i-1}$. Let $w_i=e_i+\beta\kappa_ix_i$. Line~7 of
Algorithm~\ref{alg:damped} gives $w_i-w_{i-1}=\beta\Delta\kappa_i\,x_{i-1}$ and
$\bar u_i=w_i+(1-\beta)\kappa_ix_{i-1}$, so Algorithm~\ref{alg:damped} is exactly
\begin{align}\label{eq:w-scheme}
w_i=w_{i-1}+\beta\Delta\kappa_i\,x_{i-1},\qquad
x_i=F_i\bigl(w_i+(1-\beta)\kappa_i\,x_{i-1}\bigr),\qquad
w_0=\epsilon,\ \ x_0=F_0(\epsilon),
\end{align}
with the noise state recovered as $e_i=w_i-\beta\kappa_ix_i$. This identity is algebraic: it holds
for every $\beta\in\mathbb{R}$, of which $[0,1]$ is only the interpolating range, and does not
assume $H_t=m_t$. Each step is an explicit Euler step for $w$ followed by one Picard iteration,
warm-started at $x_{i-1}$, of the implicit relation $x=F_i(w_i+(1-\beta)\kappa_ix)$. Letting the
grid shrink yields the differential-algebraic system
\begin{align}\label{eq:beta-ode}
\frac{\mathrm dw}{\mathrm d\kappa}=\beta\,x(\kappa),\qquad
x(\kappa)=F_\kappa\bigl(w(\kappa)+(1-\beta)\kappa\,x(\kappa)\bigr),\qquad w(0)=\epsilon .
\end{align}
In the input coordinate $\bar u=w+(1-\beta)\kappa x$ it reads
$\mathrm d\bar u/\mathrm d\kappa=x+(1-\beta)\kappa\,\mathrm dx/\mathrm d\kappa$: the
probability-flow drift with $H_t$ in place of $m_t$, plus a defect rate scaled by $1-\beta$. Its
discrete counterpart is $\bar u_i=\bar u_{i-1}+\Delta\kappa_ix_{i-1}+d_i$ with
$d_i=(1-\beta)\kappa_{i-1}(x_{i-1}-x_{i-2})$ for $i\ge2$ and $d_1=0$. At $\beta=1$ the defect
vanishes and Algorithm~\ref{alg:damped} is the Euler scheme of the probability-flow ODE. At $\beta=0$ one has
$w\equiv\epsilon$, and $x(\kappa_t)$ is a fixed point of $\Phi_t(x)=H_t(a_tx+b_t\epsilon)$. In
general, $\beta$ sets the transport speed of the noise state and $1-\beta$ weights the implicit
coupling.

\begin{theorem}[Continuous limit of Algorithm~\ref{alg:damped} for arbitrary $\beta$]\label{thm:beta-flow}
Fix $\beta\in\mathbb{R}$ and $\epsilon$. Suppose that each $F_i$ is globally
$\ell_i$-Lipschitz, let $\ell=\max_i\ell_i$, and assume
$q:=|1-\beta|\max_i\kappa_i\ell_i<1$. Let $(w,x)$ solve Eq.~(\ref{eq:beta-ode}) on
$[0,\kappa_v]$, let $\omega=\max_i\|x(\kappa_i)-x(\kappa_{i-1})\|$ and $h=\max_i\Delta\kappa_i$, and,
let $x$ be $K$-Lipschitz in $\kappa$. With $L=|\beta|\ell/(1-q)$, the iterates of
Algorithm~\ref{alg:damped} satisfy, for $i=0,\ldots,v$,
\begin{align}\label{eq:beta-flow-bound}
\|x_i-x(\kappa_i)\|\le\frac{1-q^i}{1-q}\Bigl[q\,\omega
+|\beta|\,\ell\,\kappa_ie^{L\kappa_i}\Bigl(\frac{Kh}{2}+\frac{q\,\omega}{1-q}\Bigr)\Bigr].
\end{align}
\end{theorem}

 The proof is deferred to ~\ref{app:proofs}.

Since $\omega\le Kh$, the bound is $O(h)$ for every admissible $\beta$ and contains no
step-independent floor. At $\beta=1$ one has $q=0$ and it reduces to the Euler bound
$\tfrac12\ell K\kappa_ie^{\ell\kappa_i}h$, with no contraction condition. For the ideal denoiser,
$\kappa_i\ell_i=\rho_{t_i}$, so $q<1$ is the global form of $|1-\beta|\rho_t<1$: the lagged
Picard step is stable when $\beta$ is close enough to one, and the admissible interval shrinks
between separated modes where $\rho_t>1$. The fixed-noise sampler is the case $\beta=0$.

\begin{corollary}[Fixed-noise sampler]\label{cor:fixed-point}
Let $\beta=0$ and $\bar\rho=\max_i\kappa_i\ell_i<1$, so that each $\Phi_{t_i}$ is
$\bar\rho$-Lipschitz with a unique fixed point $x^*(t_i)$. If $x^*$ is $K$-Lipschitz in $\kappa$ and
$\max_i\Delta\kappa_i\le h$, then
\begin{align}\label{eq:fixed-point-bound}
\|x_i-x^*(t_i)\|\le\frac{\bar\rho(1-\bar\rho^{\,i})}{1-\bar\rho}\,Kh
\le\frac{\bar\rho Kh}{1-\bar\rho},\qquad i=0,\ldots,v .
\end{align}
\end{corollary}

The proof is deferred to ~\ref{app:proofs}.

For a fixed endpoint $t_v>0$, Corollary~\ref{cor:fixed-point} identifies the fine-grid limit
as the intermediate grid points are refined:
$\operatorname{Law}(x_v)\to\operatorname{Law}(x^*(t_v))$, which in general differs from $P_X$.
More generally, Eq.~(\ref{eq:beta-ode}) need not preserve the marginals for $\beta\ne1$, so
refining the grid removes the discretization error but need not remove the bias of the limit. The next result
measures the distance to $P_X$ directly.

\begin{theorem}[Distributional bound for Algorithm~\ref{alg:damped}]\label{thm:algorithm-bound}
Let $\ell_i$ be global Lipschitz constants for $F_i$, as in Theorem~\ref{thm:beta-flow}.
Let $\bar u^*$ solve the probability-flow ODE $\mathrm d\bar u^*/\mathrm d\kappa=m_t(b_t\bar u^*)$
from $\bar u^*(0)=\epsilon$, write $\bar u^*_i=\bar u^*(\kappa_i)$, and define
\begin{gather*}
\eta_i=\bigl\|F_i(\bar u^*_i)-m_{t_i}(b_{t_i}\bar u^*_i)\bigr\|,\\
\tau_i=\bigl\|\bar u^*_i-\bar u^*_{i-1}-\Delta\kappa_i\,m_{t_{i-1}}(b_{t_{i-1}}\bar u^*_{i-1})\bigr\|,\\
\Gamma_{i,v}=\prod_{j=i+1}^{v}\bigl(1+\Delta\kappa_j\ell_{j-1}\bigr),\qquad
E_v=\sum_{i=1}^{v}\Gamma_{i,v}\bigl(\Delta\kappa_i\eta_{i-1}+\tau_i\bigr).
\end{gather*}
Assume this ODE is well posed and transports the initial Gaussian law to the stated path marginals. If the first moments are finite, then
\begin{align}\label{eq:algorithm-w1-bound}
W_1\bigl(\operatorname{Law}(x_v),P_X\bigr)
\le{}&\mathbb{E}\bigl\|m_{t_v}(X_{t_v})-X\bigr\|+\mathbb{E}\,\eta_v\nonumber\\
&+\ell_v\,\mathbb{E}\Bigl[E_v+|1-\beta|\sum_{i=2}^{v}\Gamma_{i,v}\,\kappa_{i-1}\|x_{i-1}-x_{i-2}\|\Bigr].
\end{align}
\end{theorem}

 The proof is deferred to ~\ref{app:proofs}.

Theorem~\ref{thm:algorithm-bound} separates the final-time reconstruction error, network error,
discretization error, and the damped noise defect. The last term vanishes at $\beta=1$.
For $\beta\ne1$ it generally does not vanish as $h\to0$; for a differentiable limit path,
its bound approaches a flow-amplified version of
$|1-\beta|\int_0^{\kappa_v}\kappa\|\mathrm dx/\mathrm d\kappa\|\,\mathrm d\kappa$.
It can vanish for special paths, including a constant $x(\kappa)$. No contraction is assumed; the amplification $\Gamma_{i,v}$ is finite whenever
the $\ell_i$ are. For the ideal denoiser, a valid global bound is
$\ell_i=\kappa_i\sup_u\|\operatorname{Cov}(X\mid X_{t_i}=u)\|$ when this supremum is finite, and for
Gaussian data on a fine grid
$\Gamma_{i,v}\approx\sqrt{(1+\sigma^2\kappa_v^2)/(1+\sigma^2\kappa_i^2)}$. The bound is
conditional: the training loss alone does not certify small $\eta_i$ off the data manifold. The
Gaussian case makes the $\beta$-dependent bias explicit.

\begin{proposition}[Gaussian data]\label{prop:gauss-beta}
Let $X\sim\mathcal{N}(\mu,\sigma^2I_m)$ with $\sigma>0$ and $H_t=m_t$, so that
$F_\kappa(\bar u)=\mu+\frac{\sigma^2\kappa}{1+\sigma^2\kappa^2}(\bar u-\kappa\mu)$.
\begin{enumerate}
\item[(i)] While $1+\beta\sigma^2\kappa^2>0$, Eq.~(\ref{eq:beta-ode}) has the solution
\begin{align}\label{eq:gauss-beta}
x(\kappa)=\mu+\frac{\sigma^2\kappa}{\sqrt{1+\beta\sigma^2\kappa^2}}\,\epsilon,\qquad
\operatorname{Law}\bigl(x(\kappa)\bigr)=\mathcal{N}\Bigl(\mu,\frac{\sigma^4\kappa^2}{1+\beta\sigma^2\kappa^2}I_m\Bigr).
\end{align}
For $\beta<0$ the solution blows up at $\kappa=(\sigma\sqrt{-\beta})^{-1}$.
\item[(ii)] $\operatorname{Law}(m_t(X_t))=\mathcal{N}\bigl(\mu,\frac{\sigma^4\kappa^2}{1+\sigma^2\kappa^2}I_m\bigr)$,
which equals Eq.~(\ref{eq:gauss-beta}) for $\kappa>0$ if and only if $\beta=1$. For $\beta>0$,
$\operatorname{Law}(x(\kappa))\to\mathcal{N}(\mu,\sigma^2\beta^{-1}I_m)$ as $\kappa\to\infty$, so
the limiting error is $W_2=\sqrt m\,\sigma\,|\beta^{-1/2}-1|$; for $\beta=0$ the variance grows as
$\sigma^4\kappa^2$.
\item[(iii)] The lag factor of the Picard step in Eq.~(\ref{eq:w-scheme}) is
$|1-\beta|\sigma^2\kappa_i^2/(1+\sigma^2\kappa_i^2)$. It is below one on every grid if and only if
$\beta\in[0,2]$; for $\beta>2$ it exceeds one once $\kappa_i>(\sigma\sqrt{\beta-2})^{-1}$.
\end{enumerate}
\end{proposition}

 The proof is deferred to ~\ref{app:proofs10}.

Thus $\beta$ acts as an inverse temperature in the large-$\kappa$ limit: $\beta\in(0,1)$
over-disperses, $\beta>1$ contracts toward the mean, and only $\beta=1$ reproduces the target
marginals. In a scalar check with $\sigma=0.5$, $\kappa_v=20$ and $v=4000$ steps uniform in
$\log\kappa$, the empirical standard deviation of $x_v$ matched Eq.~(\ref{eq:gauss-beta}) within
$1\%$ for $\beta\in\{0.25,0.5,1,1.5,1.9\}$, while $\beta=2.5$ diverged, as predicted by (iii).
At $\beta=0$ the match was slower ($4.22$ versus $5.0$), consistent with $q\to1$ in
Theorem~\ref{thm:beta-flow}.

\subsection{Extension to Conditional Information}
\label{sec:cond}

Similar to conditional autoencoders that support controlled sample generation, conditional
information $c$ (e.g., labels and metadata) can be attached to any input sample $x$. Accordingly, we
incorporate $c$ into our model, giving the objective
\begin{align}\label{eq410}
	\inf_{\theta}\left\{\mathbb{E}_{(X,C)\sim P_{X,C},\,\epsilon,t}
	\left[d\bigl(X,R_{\theta,t}(X,\epsilon,C)\bigr)\right]
	+\lambda D(Q_{\theta,2},P_r)\right\},
\end{align}
where $R_{\theta,t}(x,\epsilon,c)$ is Eq.~(\ref{eq4}) with condition $c$ supplied to the
conditioned network, $Q_{\theta,2}$ is the aggregate latent distribution of its time-variant latent code, and
$\theta$ collects network parameters. The random variables $\epsilon,t$ are independent of
$(X,C)$. Decoder skip connections may receive intermediate features of $x_t$, but no direct
copy of the clean target $x$. Skip connections pass intermediate features to later layers to support reconstruction;
they do not themselves introduce additional randomness. When sample
labels are used as conditional information, diffusion models can act as classifiers
\citep{li2023your}. Inspired by this observation, we define the \emph{Wasserstein classifier} (WC)
through the decision rule
\begin{align}\label{eq5}
	S_t(c_i;x):=\mathbb{E}_{\epsilon}\left[d\bigl(x,R_{\theta,t}(x,\epsilon,c_i)\bigr)\right],
	\qquad \hat c(x)=\operatorname*{arg\,min}_{c_i\in\{c_1,\ldots,c_K\}}S_t(c_i;x),
\end{align}
where $K$ is the number of classes and $t$ is held fixed. In practice the expectation
is approximated by averaging scores from sampled noise vectors.
To use this classifier, we train the model in Eq.~(\ref{eq410}) using sample labels as supervision.
Given a test sample $x$ and a fixed time $t$, we first construct the perturbed sample $x_t$ according
to Eq.~(\ref{eq:path}). Next, we use each candidate class label as conditional information to perform
denoising and recover clean samples. Using Eq.~(\ref{eq5}), the WC selects the class with the minimal
transport cost among all $K$ candidates. Our experiments show that setting $t=0$, for which
$x_0=x$ and the model receives the unperturbed test sample, achieves good performance on datasets
with distribution shift. At $t=0$, the term $t^sU\epsilon$ vanishes, so noise averaging in Eq.~(\ref{eq5}) is unnecessary for the stated deterministic network. Diffusion classifiers \citep{li2023your,ICLR2025_28a80012} use pre-trained diffusion
models and predict noise as the training objective. In contrast, our WC predicts clean data under a
general transport cost, which distinguishes it from existing diffusion classifiers.
\subsection{A Loss-Independent Invertible Parameterization of the Prediction Target}
\label{sec:param}

This subsection separates two choices: which variable the network
predicts, and which transport cost $d$ is used in Eq.~(\ref{eq3}). We show that $x$-prediction,
$\epsilon$-prediction, $v$-prediction and residual prediction are different coordinates of the
same invertible two-channel system, and that each gives an exact reconstruction-loss reparameterization for
any cost of the form $d(x,y)=\psi(\|x-y\|)$. As in Section~\ref{sec:theory}, we take $U=I$, write
$X_t=a_tX+b_t\epsilon$ with $a_t=(1-t)^s$, $b_t=t^s$, and set
\[
c_t=\sqrt{a_t^2+b_t^2},\qquad \bar a_t=a_t/c_t,\qquad \bar b_t=b_t/c_t,\qquad
y_t=X_t/c_t=\bar a_tX+\bar b_t\epsilon ,
\]
so that $\bar a_t^2+\bar b_t^2=1$. Throughout, $b_t>0$, i.e.\ $t\in(0,1]$.

\paragraph{The two-channel template.}
Let $\zeta=(X,\epsilon)\in\mathbb{R}^{d_x}\times\mathbb{R}^{d_x}$ and let $q_t=A_t\zeta$ for an invertible
matrix $A_t\in\mathbb{R}^{2d_x\times2d_x}$ whose entries are known functions of $t$, with $A_t$ and
$A_t^{-1}$ bounded on the time interval in use. Because only $X_t$ is available at sampling time,
the first channel is fixed to $Y_t^{(1)}=y_t$, i.e.\ the first block row of $A_t$ is
$[\bar a_tI\ \ \bar b_tI]$. A network $G_\theta$ with parameters $\theta$ predicts the second channel,
$G_\theta(y_t,t)\approx Y_t^{(2)}$, and the clean sample and noise are recovered as
\begin{align}\label{eq:app-param-recover}
	\begin{bmatrix}\widehat X_\theta\\ \widehat\epsilon_\theta\end{bmatrix}
	=A_t^{-1}\begin{bmatrix}y_t\\ G_\theta(y_t,t)\end{bmatrix}.
\end{align}
With $\Pi_X$ denoting projection onto the $X$ block, the branch-regularized objective
corresponding to Eqs.~(\ref{eq4}) and~(\ref{eq410}) takes the form
\begin{align}\label{eq:app-param-objective}
	\mathcal{L}_{A}(\theta)
	=\mathbb{E}_{X,\epsilon,t}\Bigl[d\Bigl(X,\ \Pi_XA_t^{-1}
	\begin{bmatrix}y_t\\ G_\theta(y_t,t)\end{bmatrix}\Bigr)\Bigr]
	+\lambda D(Q_{\theta,2},P_r),
\end{align}
where $Q_{\theta,2}$ is the aggregate latent distribution of the time-variant latent code $z_2$ of
Eq.~(\ref{eq4}), and $d$ is any measurable nonnegative transport cost; no squared, $\ell_1$, pseudo-Huber or Cauchy form is
assumed. Since $A_t$ is invertible, the choice of $A_t$ changes the regression coordinate and its
conditioning. For unrestricted function classes, it leaves the family of representable reconstructions unchanged. The denoiser used by
Algorithm~\ref{alg:damped} is $H_t(X_t)=\widehat X_\theta$.

\paragraph{Scalar second channel.}
Take $Y_t^{(2)}=p_tX+r_t\epsilon$ with scalar coefficients, so that
\begin{align}\label{eq:app-two-channel}
	A_t=\begin{bmatrix}\bar a_tI&\bar b_tI\\ p_tI&r_tI\end{bmatrix},\qquad
	\Delta_t:=\bar a_tr_t-\bar b_tp_t,\qquad
	A_t^{-1}=\frac{1}{\Delta_t}\begin{bmatrix}r_tI&-\bar b_tI\\ -p_tI&\bar a_tI\end{bmatrix},
\end{align}
which is invertible if and only if $\Delta_t\ne0$. Independently, the skip-and-scale
data-prediction form used by EDM \citep{karras2022edm} reads
\begin{align}\label{eq:app-skip-out}
	\widehat X_\theta=c_{\mathrm{skip}}(t)\,X_t+c_{\mathrm{out}}(t)\,G_\theta(y_t,t),\qquad
	c_{\mathrm{out}}(t)\ne0 .
\end{align}

\begin{proposition}[Unified coordinates for prediction targets]\label{prop:app-two-channel}
	Let $b_t>0$.
	\begin{enumerate}
		\item[(i)] For any $(c_{\mathrm{skip}},c_{\mathrm{out}})$ with $c_{\mathrm{out}}\ne0$, set
		\begin{align}\label{eq:app-pr}
			p_t=\frac{1-c_{\mathrm{skip}}a_t}{c_{\mathrm{out}}},\qquad
			r_t=-\frac{c_{\mathrm{skip}}b_t}{c_{\mathrm{out}}}.
		\end{align}
		Then $\Delta_t=-\bar b_t/c_{\mathrm{out}}\ne0$, the regression target is
		$Y_t^{(2)}=(X-c_{\mathrm{skip}}X_t)/c_{\mathrm{out}}$, Eq.~(\ref{eq:app-param-recover}) returns
		exactly Eq.~(\ref{eq:app-skip-out}), and
		$\widehat\epsilon_\theta=(X_t-a_t\widehat X_\theta)/b_t$. Conversely, every $(p_t,r_t)$ with
		$\Delta_t\ne0$ corresponds to the unique pair $c_{\mathrm{skip}}=r_t/(\Delta_tc_t)$,
		$c_{\mathrm{out}}=-\bar b_t/\Delta_t$. Hence the matrices in Eq.~(\ref{eq:app-two-channel}) and
		the skip-and-scale parameterizations are in one-to-one correspondence.
		\item[(ii)] The four common targets are special cases:
		\begin{align}\label{eq:app-four-targets}
			\renewcommand{\arraystretch}{1.3}
			\begin{array}{l|cc|cc|c|c}
				\text{target} & c_{\mathrm{skip}} & c_{\mathrm{out}} & p_t & r_t & Y_t^{(2)} & \Delta_t\\ \hline
				x\text{-prediction} & 0 & 1 & 1 & 0 & X & -\bar b_t\\
				\epsilon\text{-prediction} & 1/a_t & -b_t/a_t & 0 & 1 & \epsilon & \bar a_t\\
				v\text{-prediction} & a_t/c_t^2 & -\bar b_t & -\bar b_t & \bar a_t & \bar a_t\epsilon-\bar b_tX & 1\\
				\text{residual prediction} & 1 & b_t & (1-a_t)/b_t & -1 & (X-X_t)/b_t & -1/c_t
			\end{array}
		\end{align}
		$\epsilon$-prediction requires $a_t>0$, i.e.\ $t<1$; the other three are invertible on all of
		$(0,1]$. Up to the sign convention $\Delta_t>0$, $v$-prediction is the only case in which $A_t$ is
		orthogonal; then $X=\bar a_ty_t-\bar b_tv_t$ and $\epsilon=\bar b_ty_t+\bar a_tv_t$ with
		$v_t=\bar a_t\epsilon-\bar b_tX$. Residual prediction is $\widehat X_\theta=X_t+b_tG_\theta$.
		\item[(iii)] For every $\Delta_t\ne0$, pointwise,
		\begin{align}\label{eq:app-two-channel-error}
			X-\widehat X_\theta=c_{\mathrm{out}}(t)\bigl(Y_t^{(2)}-G_\theta\bigr),\qquad
			\epsilon-\widehat\epsilon_\theta=-\kappa_t\,c_{\mathrm{out}}(t)\bigl(Y_t^{(2)}-G_\theta\bigr).
		\end{align}
		Consequently, for $d(x,y)=\psi(\|x-y\|)$,
		$d(X,\widehat X_\theta)=\psi\bigl(|c_{\mathrm{out}}(t)|\,\|Y_t^{(2)}-G_\theta\|\bigr)$, and every
		choice of $(p_t,r_t)$ yields the same set of representable $\widehat X_\theta$ under unrestricted measurable function classes and the same
		minimum of the unregularized reconstruction risk. Equality of the full regularized
objectives additionally requires preserving the latent code and its penalty; an output-coordinate
change alone does not guarantee this.
	\end{enumerate}
\end{proposition}
The proof is given in ~\ref{app:param-proof}.

\paragraph{Implied time weights.}
Proposition~\ref{prop:app-two-channel}(iii) shows that each target rewrites Eq.~(\ref{eq3})
exactly only if the regression error is rescaled by $|c_{\mathrm{out}}(t)|$. For example, for
$v$-prediction and any nondecreasing $\psi$,
\[
\mathcal{L}_{v,\psi}(\theta)=\mathbb{E}_{X,\epsilon,t}\Bigl[\psi\bigl(\bar b_t\,\|v_t-G_\theta(y_t,t)\|\bigr)\Bigr]
+\lambda D(Q_{\theta,2},P_r)
\]
has the same reconstruction term as the branch-regularized objective with $d=\psi(\|\cdot\|)$, including the pseudo-Huber cost of
Eq.~(\ref{eq:pseudo-huber}). If instead the loss is applied directly to
$\|Y_t^{(2)}-G_\theta\|$, the reconstruction residual is amplified by $|c_{\mathrm{out}}(t)|^{-1}$;
for the squared cost this is the time weight $|c_{\mathrm{out}}(t)|^{-2}$, namely
\[
\renewcommand{\arraystretch}{1.2}
\begin{array}{l|cccc}
	\text{target} & x & \epsilon & v & \text{residual}\\ \hline
	\text{weight on }\|X-\widehat X_\theta\|^2 & 1 & \kappa_t^2 & 1+\kappa_t^2 & b_t^{-2}
\end{array}
\]
The targets therefore differ in practice through their time weights and the scale of the regression
variable, while the two-channel system still represents the same pair $(X,\epsilon)$. For the unregularized reconstruction risk, assuming existence and integrability,
a strictly convex cost gives a unique conditional optimum. This optimum is the corresponding conditional Bayes estimate, which
is the ideal denoiser $m_t$ only for the squared cost.

\paragraph{The $\epsilon$-prediction objective.}
Take the second row of Eq.~(\ref{eq:app-four-targets}): $(p_t,r_t)=(0,1)$,
$c_{\mathrm{out}}=-\kappa_t^{-1}$ and $Y_t^{(2)}=\epsilon$. Writing $E_\theta=G_\theta$,
\[
\widehat\epsilon_\theta=E_\theta(y_t,t),\qquad
\widehat X_\theta=\frac{X_t-b_tE_\theta(y_t,t)}{a_t},\qquad
X-\widehat X_\theta=-\kappa_t^{-1}\bigl(\epsilon-E_\theta(y_t,t)\bigr),
\]
so the branch-regularized reconstruction objective with $d=\psi(\|\cdot\|)$ can be written, if the latent penalty is preserved, as
\[
\mathcal{L}_{\epsilon,\psi}(\theta)=\mathbb{E}_{X,\epsilon,t}\Bigl[\psi\Bigl(\kappa_t^{-1}\|\epsilon-E_\theta(y_t,t)\|\Bigr)\Bigr]
+\lambda D(Q_{\theta,2},P_r),\qquad \kappa_t^{-2}=\Bigl(\frac{t}{1-t}\Bigr)^{2s}.
\]
For the squared cost, finite second moments and $\lambda=0$ the optimum is $E_t^*(u)=\mathbb{E}[\epsilon\mid X_t=u]$,
which maps to $\widehat X=m_t$, the same optimum as $x$-prediction. Although $\kappa_t^{-2}\to\infty$
as $t\to1$, the optimal residual satisfies
$\mathbb{E}\|\epsilon-E_t^*\|^2=\kappa_t^2\,\mathbb{E}\operatorname{tr}\operatorname{Cov}(X\mid X_t)$,
so the weighted integrand stays bounded by $\operatorname{tr}\operatorname{Cov}X$; any network error
near $t=1$ is nevertheless amplified by $\kappa_t^{-1}$. Dropping the weight gives the standard DDPM
loss $\mathbb{E}\|\epsilon-E_\theta\|^2$, which equals the squared version of Eq.~(\ref{eq3}) with
weight $\kappa_t^2$ and is no longer equivalent to it; the truncated weight
$\min(1,\gamma\kappa_t^{-2})$ corresponds to the Min-SNR-$\gamma$ weight $\min(\kappa_t^2,\gamma)$
in $x$ space.

\paragraph{Interface with the sampler.}
Algorithm~\ref{alg:damped} only calls the denoiser $H_{t_i}$, so any target is used by setting
$H_t=\widehat X_\theta$ from Eq.~(\ref{eq:app-param-recover}); at $\beta=1$ the noise state equals
$\widehat\epsilon_\theta$. The exception is $\epsilon$-prediction at $t_0=1$: there $a_1=0$ and
$\Delta_1=\bar a_1=0$, so $\widehat X_\theta$ is undefined and the initial estimate $x_0$ must be
supplied separately, for instance by an estimate of the data mean or by using a separately specified initialization at $t_0<1$, which changes Algorithm~\ref{alg:damped} and its analysis. These
reparameterizations change the conditioning of the regression and its time weighting, not the
representable function class of Eq.~(\ref{eq3}); whether one of them lowers FID has to be checked
at fixed architecture, training budget and NFE.
\section{Experimental Results}
\label{sec:exp}

In this section, we evaluate TAWAE on data generation tasks and the Wasserstein classifier (WC) on distribution
shift tasks. We implement $g_1\circ f_1(\cdot)$ using linear autoencoders such as principal component
analysis (PCA), while $g_2\circ f_2(\cdot)$ is based on a U-Net architecture
\citep{ronneberger2015unet}. Our model is optimized using Adam \citep{kingma2015adam} without weight
decay, and we apply an exponential moving average (EMA) with a decay rate of $0.9999$. All pixel
values are normalized to $[-1, 1]$. We set the dimension of $x$ to match that of $\epsilon$, so $U$ is
the identity matrix. For the divergence $D(\cdot,\cdot)$ in Eqs.~(\ref{eq33}) and~(\ref{eq410}), we
use a sum of inverse multiquadratic kernels \citep{tolstikhin2018wasserstein} over a set
$\mathcal{S}$ of scales:
\begin{align}\label{eq:imq-kernel}
	k(z,z')=\sum_{\sigma\in\mathcal{S}}\frac{\sigma C}{\sigma C+\|z-z'\|^2},
\end{align}
where $C>0$ denotes the base scale and $z,z'\in\mathcal{Z}$. We set
$D(Q_{\theta,2},P_r)=\operatorname{MMD}_k^2(Q_{\theta,2},P_r)$ in training.
Since the pseudo-Huber loss
\citep{pmlr-v202-song23a,song2024improved,geng2025consistency} is more robust to outliers than the
squared $\ell_2$ loss, we adopt it as our transport cost:
\begin{align}\label{eq:pseudo-huber}
	d_\alpha(x,x')=\sqrt{\|x-x'\|^2+\alpha^2}-\alpha,
\end{align}
where $\alpha>0$ is a hyperparameter and $x,x'\in\mathcal{X}$. Full architectural and optimization
details are given in Appendix~\ref{app:extra}.

\subsection{Experiments on Image Generation}
\label{sec:exp-gen}

\begin{wrapfigure}{r}{0.34\textwidth}
	\vspace{-10pt}
	\centering
	\includegraphics[width=0.30\textwidth, height=0.5in]{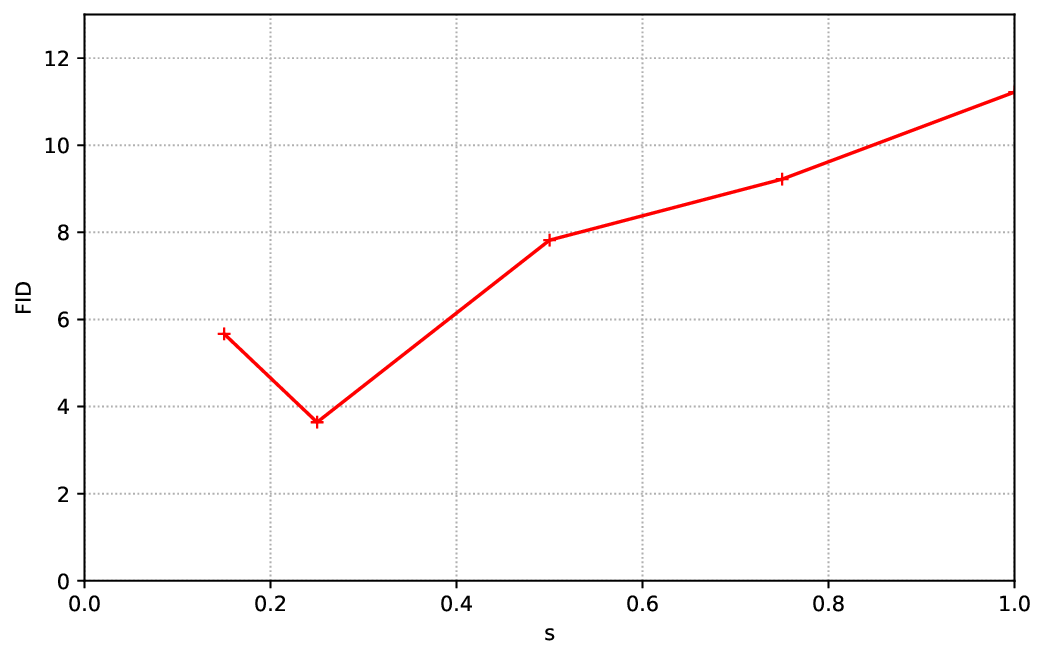}
	\caption{Fr\'echet Inception distance (FID) versus the trajectory exponent $s$ on CIFAR-10.}
	\label{fig:sweep-s}
	\vspace{-10pt}
\end{wrapfigure}
We evaluate TAWAE on three image datasets: CIFAR-10 \citep{krizhevsky2009learning}, CelebA-64
\citep{Liu2014DeepLF} and MNIST \citep{lecun1998mnist}. We use the Fr\'echet Inception distance (FID)
\citep{heusel2017fid} to evaluate image generation quality, which compares Gaussian approximations to the feature distributions of generated and real images. The trajectory is constructed as in
Eq.~(\ref{eq:path}), where the trajectory exponent $s$ directly influences the resulting trajectory. We
first investigate how $s$ affects generation performance. Figure~\ref{fig:sweep-s} shows our results
on CIFAR-10 for different values of $s$. As the figure illustrates, the performance of TAWAE varies
with $s$, and the lowest FID is achieved at $s=0.25$. Thus $s=0.25$ performs better than $s=1$ under the tested training and sampling setup.

\begin{figure}[ht]
	\centering
	\begin{subfigure}{0.30\linewidth}
		\centering
		\includegraphics[width=0.8\textwidth, height=0.5in]{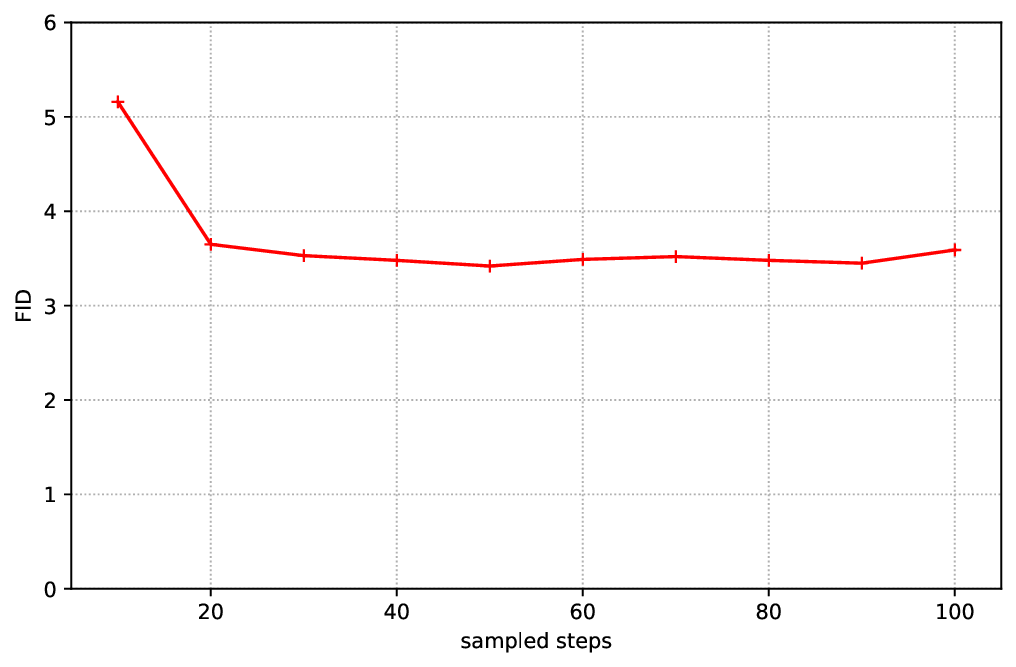}
		\caption{CIFAR-10}
	\end{subfigure}
	\hfill
	\begin{subfigure}{0.30\linewidth}
		\centering
		\includegraphics[width=0.8\textwidth, height=0.5in]{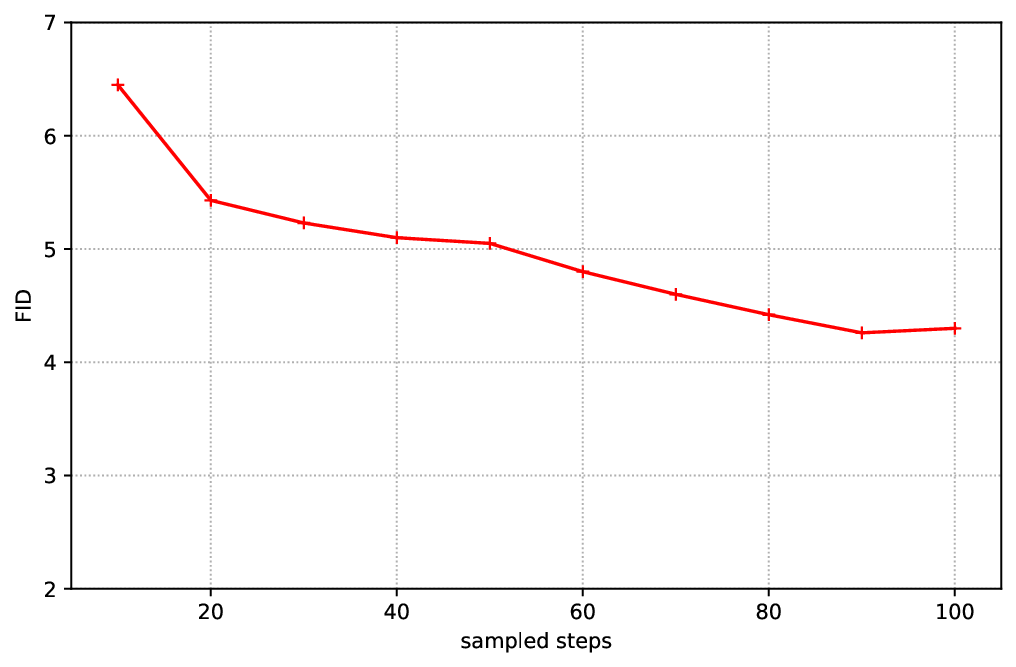}
		\caption{CelebA-64}
	\end{subfigure}
	\hfill
	\begin{subfigure}{0.30\linewidth}
		\centering
		\includegraphics[width=0.8\textwidth, height=0.5in]{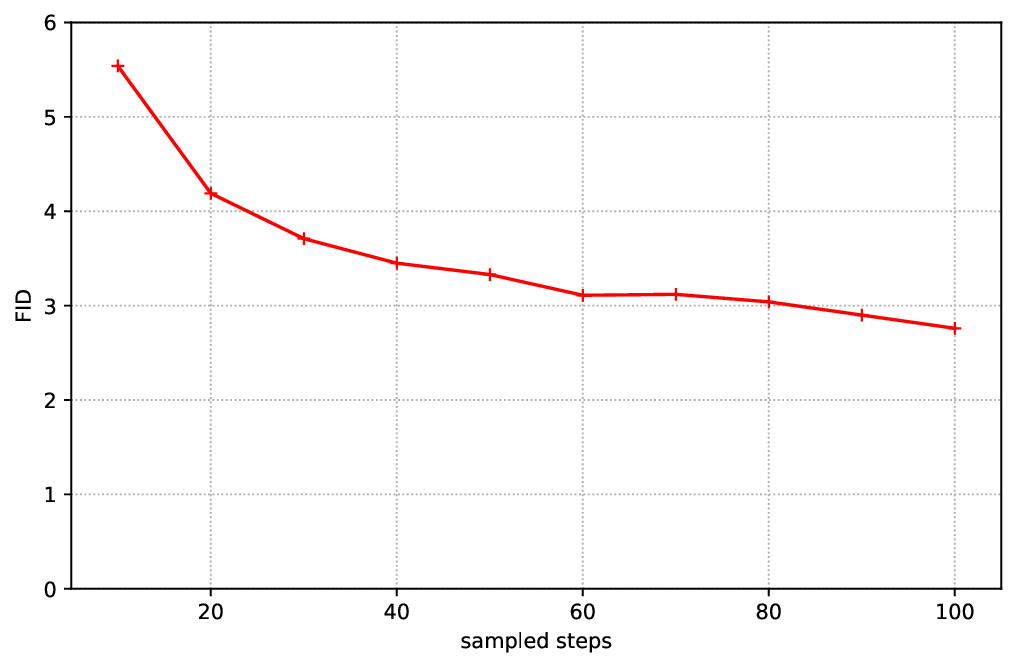}
		\caption{MNIST}
	\end{subfigure}
	\caption{FID versus the number of sampling steps $v$ for the original fixed-noise sampler (the $\beta=0$ case of Algorithm~\ref{alg:damped}) on the three
	datasets. Lower FID is better.}
	\label{fig:steps}
\end{figure}

\begin{figure}[ht]
	\centering
	\begin{subfigure}{0.30\linewidth}
		\centering
		\includegraphics[width=0.8\textwidth, height=1in]{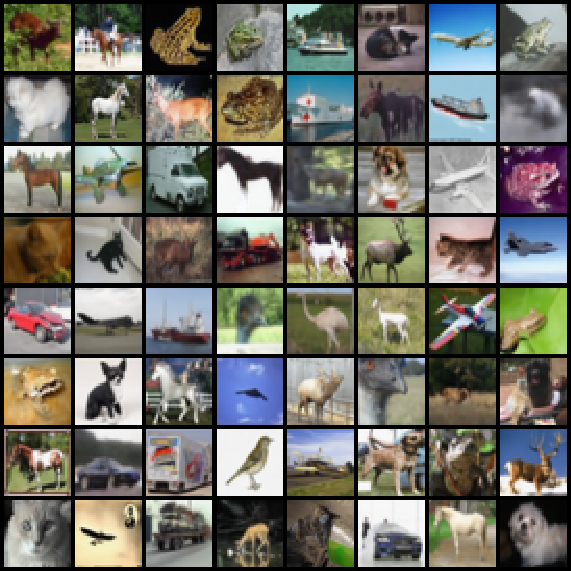}
		\caption{CIFAR-10}
	\end{subfigure}
	\hfill
	\begin{subfigure}{0.30\linewidth}
		\centering
		\includegraphics[width=0.8\textwidth, height=1in]{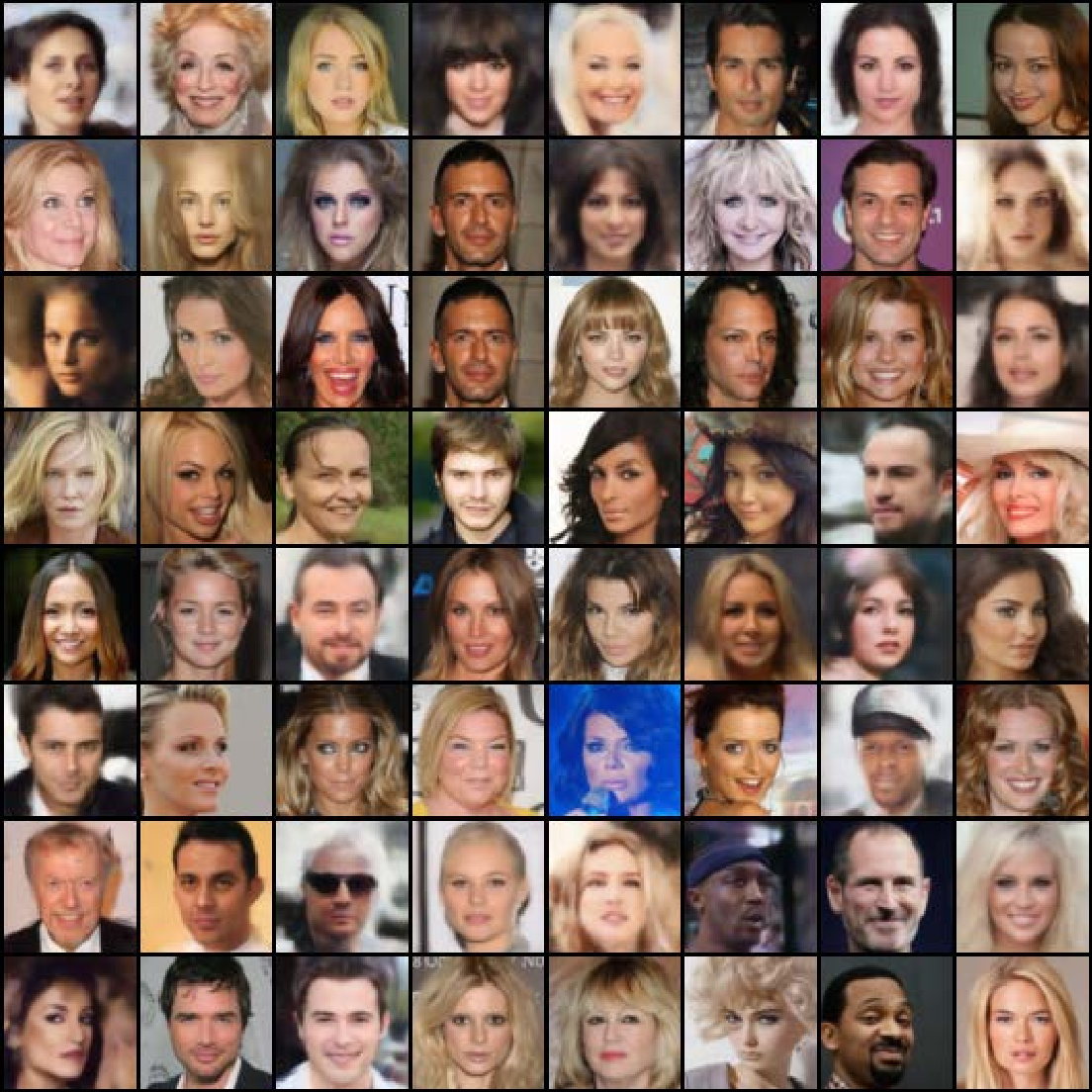}
		\caption{CelebA-64}
	\end{subfigure}
	\hfill
	\begin{subfigure}{0.30\linewidth}
		\centering
		\includegraphics[width=0.8\textwidth, height=1in]{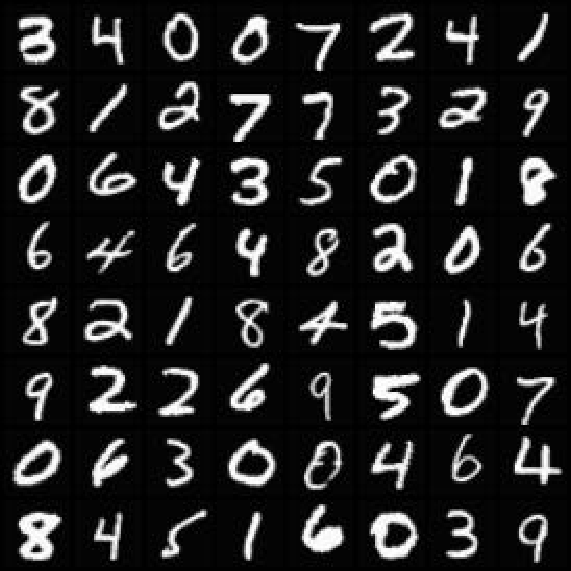}
		\caption{MNIST}
	\end{subfigure}
	\caption{Images generated by TAWAE with the original fixed-noise sampler ($\beta=0$ in Algorithm~\ref{alg:damped}):
	(a) CIFAR-10 after 50 sampling steps, (b) CelebA-64 after 10 sampling steps and (c) MNIST after 99
	sampling steps.}
	\label{fig:samples}
\end{figure}

For comparison, we use published results of existing methods on CIFAR-10. The comparison
methods include EDM \citep{karras2022edm}, DDPM \citep{NEURIPS2020_4c5bcfec}, ScoreSDE
\citep{song2021scoresde}, DDIM \citep{song2021denoising}, FM \citep{lipman2023flow} and conditional FM
with minibatch optimal transport (OT-CFM) \citep{tong2024improving}. We also report the NFE of
each method; all
quantitative results are summarized in Table~\ref{tab:cifar}. Figure~\ref{fig:steps}(a) shows FID
under multi-step inference and Figure~\ref{fig:samples}(a) shows the generated samples.

\begin{table}[ht]
	\caption{Performance of various models on the CIFAR-10 dataset. }
	\label{tab:cifar}
	\centering
	\small
	\begin{tabular}{lccccccc}
		\toprule
		Method & EDM & DDPM & ScoreSDE & DDIM & FM & OT-CFM & TAWAE \\
		\midrule
		FID & \textbf{2.01} & 3.21 & 2.20 & 4.67 & 6.35 & 3.74 & 3.56 \\
		NFE & 35 & 1000 & 2000 & 50 & 142 & 1000 & 100 \\
		\bottomrule
	\end{tabular}
\end{table}

TAWAE obtains an FID of 3.56 with 100 network evaluations, compared with 3.21 and 1000
evaluations for the reported DDPM baseline. Its FID is lower than the listed DDIM, FM and
OT-CFM results, and higher than the EDM and ScoreSDE results. These published configurations
differ in architecture, training and sampling, so the table does not isolate the effect of
the prediction target or provide a controlled comparison of computational cost. For TAWAE,
100 evaluations correspond to $v=99$ updates plus the initial reconstruction.
We further evaluate TAWAE on CelebA-64 against several existing methods, including Dual-MCMC
\citep{cui2023learning}, DDPM as reported in \citep{10.24963/ijcai.2024/64}, dynamic dual-output
diffusion (DD) \citep{9880083}, DDIM \citep{song2021denoising}, Cas-DM \citep{10.24963/ijcai.2024/64}
and cold diffusion (CD) \citep{NEURIPS2023_80fe51a7}. The corresponding results are presented in the
top block of Table~\ref{tab:celeba-mnist}. Figure~\ref{fig:steps}(b) shows FID under multi-step
inference and Figure~\ref{fig:samples}(b) shows the generated samples. Since most baselines in prior
work do not report NFE, only FID values are provided here. The listed CD configuration has the highest FID. TAWAE obtains the second-lowest FID, behind DDIM; these cross-study results do not establish why the methods differ.

\begin{table}[ht]
	\caption{FID of models on the CelebA-64 (top block) and MNIST (bottom block) datasets.}
	\label{tab:celeba-mnist}
	\centering
	\small
	\begin{tabular}{lccccccc}
		\toprule
		Method & Dual-MCMC & DDPM & DD & DDIM & Cas-DM & CD & TAWAE \\
		\midrule
		FID & 5.15 & 6.34 & 5.45 & \textbf{3.26} & 5.33 & 26.14 & 4.26 \\
		\midrule
		Method & WAEs & RAEs & NCP-VAE & DDPM & SDiT & CD & TAWAE \\
		\midrule
		FID & 20.42 & 8.69 & 13.64 & 3.05 & 5.54 & 4.69 & \textbf{2.94} \\
		\bottomrule
	\end{tabular}
\end{table}

We evaluate TAWAE on MNIST against several existing methods: WAEs \citep{tolstikhin2018wasserstein},
deterministic regularized autoencoders (RAEs) \citep{Ghosh2020From}, the noise contrastive prior VAE
(NCP-VAE) \citep{10.5555/3540261.3540298}, DDPM \citep{NEURIPS2020_4c5bcfec}, the spiking diffusion
model with transformer (SDiT) \citep{Yang2024SDiTSD} and CD \citep{NEURIPS2023_80fe51a7}. Quantitative
results are presented in the bottom block of Table~\ref{tab:celeba-mnist};
Figure~\ref{fig:steps}(c) shows FID under multi-step inference and Figure~\ref{fig:samples}(c) shows
the generated samples. TAWAE has a lower reported FID than the listed WAE and other baselines on MNIST.
The branch ablation in Appendix~\ref{app:extra} supports using both branches, but does not
isolate the cause of the differences from models trained in other studies.

\subsection{Experiments on Distribution Shift Datasets}
\label{sec:exp-shift}

We evaluate the WC on three benchmark datasets with subpopulation shifts: Waterbirds
\citep{sagawa2020distributionally}, CelebA \citep{Liu2014DeepLF} and FMoW \citep{christie2018fmow}.
For all three datasets, we first extract features using DINOv3 \citep{oni2026dinov} and then feed the
resulting embeddings into our WC. Both sample labels and auxiliary attributes are used as conditional
information to group data samples. Since labels and attributes are discrete variables, we use
lookup-table encoders to map them to fixed-size embeddings. The classifier further applies group-based
weighted sampling during inference. We compare the WC against several state-of-the-art methods:
learning from failure (LfF) \citep{NEURIPS2020_eddc3427}, just train twice (JTT)
\citep{pmlr-v139-liu21f}, data balancing by subsampling and reweighting (RWY)
\citep{pmlr-v177-idrissi22a} and a generative classifier (GC) \citep{ICLR2025_28a80012}. To ensure a
fair comparison, we also implement the GC using features extracted from DINOv3. We use two standard
metrics for evaluation: in-distribution (ID) accuracy and worst-group (WG) accuracy.
\begin{table}[ht]
	\caption{Accuracy (\%) on the distribution shift benchmarks. ID denotes in-distribution accuracy and
	WG denotes worst-group accuracy. }
	\label{tab:shift}
	\centering
	\small
	\begin{tabular}{lcccccc}
		\toprule
		& \multicolumn{2}{c}{Waterbirds} & \multicolumn{2}{c}{CelebA} & \multicolumn{2}{c}{FMoW} \\
		\cmidrule(lr){2-3} \cmidrule(lr){4-5} \cmidrule(lr){6-7}
		Method & ID & WG & ID & WG & ID & WG \\
		\midrule
		LfF & 86.4 & 28.9 & 90.8 & 34.0 & 49.6 & 31.0 \\
		JTT & 88.1 & 32.9 & 91.9 & 42.1 & 52.1 & 31.8 \\
		RWY & 90.8 & 31.6 & \textbf{94.1} & \textbf{68.9} & 39.3 & 26.1 \\
		GC & 93.1 & 65.2 & 90.5 & 66.3 & 60.1 & 32.4 \\
		WC (ours) & \textbf{94.3} & \textbf{68.3} & 92.3 & 68.2 & \textbf{62.1} & \textbf{35.3} \\
		\bottomrule
	\end{tabular}
\end{table}

\begin{table}[ht]
	\caption{Ablation of attribute conditioning and the sampling scheme for the WC on Waterbirds.}
	\label{tab:ablation}
	\centering
	\small
	\begin{tabular}{ccccc}
		\toprule
		Attributes & Group sampling & Uniform sampling & ID & WG \\
		\midrule
		\checkmark & \checkmark & & \textbf{94.3} & \textbf{68.3} \\
		\checkmark & & \checkmark & 92.1 & 66.4 \\
		& \checkmark & & 91.6 & 64.7 \\
		& & \checkmark & 90.4 & 63.4 \\
		\bottomrule
	\end{tabular}
\end{table}

Table~\ref{tab:shift} reports our results on the distribution shift datasets. The WC achieves the highest ID accuracy on Waterbirds and the highest ID and WG accuracy on FMoW.
On Waterbirds, its WG accuracy is also the highest at 68.3\%; RWY achieves 31.6\%. On CelebA, RWY attains the highest
accuracy under both metrics. The GC also obtains strong results, and it is outperformed by our WC on
all three datasets. LfF and JTT yield moderate accuracy, and RWY performs poorly on Waterbirds and
FMoW despite its strong accuracy on CelebA, showing that its reported performance varies across these benchmarks. We also conduct an ablation study for the WC, reported in
Table~\ref{tab:ablation}. Comparing group sampling against uniform sampling, we see that group
sampling is beneficial under both settings of the attribute conditioning: combining attribute
information with group sampling yields the best performance, whereas uniform
sampling without attributes leads to the lowest ID and WG accuracy. The best
configuration for the WC therefore uses both attribute information and group sampling.

\section{Conclusion and Future Work}
\label{sec:conclusion}

TAWAE reconstructs clean data from a time-dependent Gaussian perturbation using two
encoder--decoder branches. Noise outsourcing provides an unrestricted representation of encoder
kernels, while the implemented architecture and branch-specific regularizer impose additional
restrictions. The model supports several reconstruction costs and label-conditioned
classification. The experiments report competitive image-generation results and improvements
over the compared generative classifier under distribution shift.

The sampling analysis distinguishes discretization error from bias in the continuous limit.
In particular, refining the fixed-noise sampler need not recover the data distribution, even
with an ideal denoiser. The contraction bounds require assumptions that are not certified for
the trained networks, and the posterior-mean analysis does not directly characterize the
pseudo-Huber training optimum. Future work should evaluate damped-noise correction on image
benchmarks and compare prediction targets under matched architectures, training budgets and
sampling costs.

\bibliographystyle{elsarticle-num}
\bibliography{egbib4}
\appendix
\section{Proof of Theorem~\ref{thm:outsourcing}}
\label{app:proofs}

Theorem~\ref{thm:outsourcing} is a variant of the noise-outsourcing lemma
\citep[Theorem~6.10]{kallenberg2002foundations}, whose Gaussian version is used in \citep{Zhou03072023}. For completeness we give a self-contained proof. Throughout, $\mathcal{X}$ and
$\mathcal{Z}$ are Borel subsets of $\mathbb{R}^{d_x}$ and $\mathbb{R}^{d_z}$, all functions are Borel
measurable, and $P_X$ denotes the law of $X$. When we say that random variables independent of $X$
exist, we mean that they can be defined on the product extension of the underlying probability space,
which leaves the law of $(X,Z)$ unchanged. We prove the statement for every $m\ge 1$. The proof has
three steps: we first reduce $Z$ to a real-valued variable, then build a conditional generator driven
by a single uniform variable, and finally obtain this uniform variable from $(\epsilon,t)$.

\begin{lemma}[Borel isomorphism]\label{lem:borel-iso}
	There exists an injective Borel map $\varphi:\mathcal{Z}\rightarrow\mathbb{R}$ such that
	$S:=\varphi(\mathcal{Z})$ is a Borel subset of $\mathbb{R}$ and the inverse
	$\varphi^{-1}:S\rightarrow\mathcal{Z}$ is Borel measurable.
\end{lemma}

\begin{proof}
	As a Borel subset of the Polish space $\mathbb{R}^{d_z}$, $\mathcal{Z}$ is a standard Borel space.
	If $\mathcal{Z}$ is countable, every subset of $\mathcal{Z}$ is Borel, so any injection
	$\varphi:\mathcal{Z}\rightarrow\mathbb{N}$ has the required properties. If $\mathcal{Z}$ is
	uncountable, Kuratowski's isomorphism theorem \citep[Theorem~15.6]{kechris1995classical} states
	that two standard Borel spaces are Borel isomorphic if and only if they have the same cardinality;
	since $\mathcal{Z}$ and $\mathbb{R}$ both have the cardinality of the continuum, there is a Borel
	bijection $\varphi:\mathcal{Z}\rightarrow\mathbb{R}$ with Borel inverse, and $S=\mathbb{R}$.
\end{proof}

\begin{lemma}[Conditional quantile generator]\label{lem:quantile}
	Let $W$ be a real-valued random variable. There exists a Borel function
	$h:[0,1)\times\mathcal{X}\rightarrow\mathbb{R}$ such that, for every $\tau\sim\mathcal{U}(0,1)$
	independent of $X$, the pairs $(X,W)$ and $(X,h(\tau,X))$ have the same distribution.
\end{lemma}

\begin{proof}
	Since $W$ takes values in $\mathbb{R}$, there is a regular conditional distribution $\nu$ of $W$
	given $X$ \citep[Theorem~6.3]{kallenberg2002foundations}: $\nu(x,\cdot)$ is a probability
	measure on $\mathbb{R}$ for every $x\in\mathcal{X}$, $x\mapsto\nu(x,B)$ is Borel for every Borel
	set $B\subseteq\mathbb{R}$, and
	\begin{align}\label{eq:rcd}
		\mathbb{P}(X\in A,\,W\in B)=\int_A \nu(x,B)\,P_X(\mathrm{d}x)
		\quad\text{for all Borel } A\subseteq\mathcal{X},\ B\subseteq\mathbb{R}.
	\end{align}
	Let $F(w\mid x)=\nu(x,(-\infty,w])$ be the conditional distribution function. For each $x$,
	$w\mapsto F(w\mid x)$ is nondecreasing and right-continuous, with limits $0$ and $1$ at $-\infty$
	and $+\infty$. Define the conditional quantile function
	\begin{align*}
		h(u,x)=\inf\{w\in\mathbb{R}: F(w\mid x)\ge u\}\quad\text{for } u\in(0,1),
		\qquad h(0,x)=0.
	\end{align*}
	For $u\in(0,1)$ the set in the infimum is nonempty and bounded below, so $h(u,x)\in\mathbb{R}$.
	By right-continuity of $F(\cdot\mid x)$, the infimum is attained, which gives the equivalence
	\begin{align}\label{eq:quantile-equiv}
		h(u,x)\le w \iff u\le F(w\mid x)\qquad\text{for all } u\in(0,1),\ w\in\mathbb{R}.
	\end{align}
	Hence $\{(u,x)\in(0,1)\times\mathcal{X}: h(u,x)\le w\}=\{(u,x): F(w\mid x)-u\ge 0\}$, which is a
	Borel set because $(u,x)\mapsto F(w\mid x)-u$ is Borel. As this holds for every $w$, $h$ is
	Borel on $[0,1)\times\mathcal{X}$.
	
	Fix $x\in\mathcal{X}$. Since $\mathbb{P}(\tau=0)=0$, Eq.~(\ref{eq:quantile-equiv}) yields
	$\mathbb{P}(h(\tau,x)\le w)=\mathbb{P}(\tau\le F(w\mid x))=F(w\mid x)$ for all $w$, so $h(\tau,x)$
	has law $\nu(x,\cdot)$. Now let $A\subseteq\mathcal{X}$ and $B\subseteq\mathbb{R}$ be Borel.
	Because $\tau$ is independent of $X$, the law of $(\tau,X)$ is the product
	$\mathcal{U}(0,1)\otimes P_X$, and Fubini's theorem together with Eq.~(\ref{eq:rcd}) gives
	\begin{align*}
		\mathbb{P}\big(X\in A,\,h(\tau,X)\in B\big)
		&=\int_A \mathbb{P}\big(h(\tau,x)\in B\big)\,P_X(\mathrm{d}x)\\
		&=\int_A \nu(x,B)\,P_X(\mathrm{d}x)
		=\mathbb{P}(X\in A,\,W\in B).
	\end{align*}
	Measurable rectangles $A\times B$ form a $\pi$-system that generates the Borel
	$\sigma$-algebra of $\mathcal{X}\times\mathbb{R}$, so by Dynkin's $\pi$-$\lambda$ theorem the laws
	of $(X,W)$ and $(X,h(\tau,X))$ coincide.
\end{proof}

\begin{lemma}[Merging the auxiliary noises]\label{lem:mod1}
	Let $\epsilon\sim\mathcal{N}(0,I_m)$ and $t\sim\mathcal{U}(0,1)$ be independent of each other and
	of $X$, let $\Phi$ be the standard normal distribution function and $\epsilon_1$ the first
	coordinate of $\epsilon$, and define
	\begin{align}\label{eq:tau}
		\tau(\epsilon,t)=\Phi(\epsilon_1)+t-\big\lfloor \Phi(\epsilon_1)+t\big\rfloor\in[0,1).
	\end{align}
	Then $\tau(\epsilon,t)\sim\mathcal{U}(0,1)$ and $\tau(\epsilon,t)$ is independent of $X$.
\end{lemma}

\begin{proof}
	The map $\tau$ is Borel. Fix $v\in[0,1)$ and $a\in[0,1]$. The map $t\mapsto v+t-\lfloor v+t\rfloor$
	is a rotation of the circle $[0,1)$, which preserves Lebesgue measure, so
	$\mathbb{P}(v+t-\lfloor v+t\rfloor\le a)=a$. Since $V:=\Phi(\epsilon_1)\in(0,1)$ is independent of
	$t$, Fubini's theorem gives $\mathbb{P}(\tau(\epsilon,t)\le a)=\int a\,\mathbb{P}_V(\mathrm{d}v)=a$,
	hence $\tau(\epsilon,t)\sim\mathcal{U}(0,1)$. This argument does not use the law of $V$. Finally,
	$\tau(\epsilon,t)$ is a measurable function of $(\epsilon,t)$, which is independent of $X$, so
	$\tau(\epsilon,t)$ is independent of $X$.
\end{proof}

\begin{proof}[Proof of Theorem~\ref{thm:outsourcing}]
	Fix any integer $m\ge 1$, and let $\epsilon\sim\mathcal{N}(0,I_m)$ and $t\sim\mathcal{U}(0,1)$
	be independent of each other and of $X$.
	
	\emph{Step 1 (reduction to a real-valued latent).} Let $\varphi$ and $S$ be as in
	Lemma~\ref{lem:borel-iso} and set $W=\varphi(Z)$, a real-valued random variable with
	$\mathbb{P}(W\in S)=1$.
	
	\emph{Step 2 (generator driven by a uniform variable).} Let $h$ be the function of
	Lemma~\ref{lem:quantile} for this $W$, and let $\tau=\tau(\epsilon,t)$ be defined by
	Eq.~(\ref{eq:tau}). By Lemma~\ref{lem:mod1}, $\tau\sim\mathcal{U}(0,1)$ is independent of $X$,
	so Lemma~\ref{lem:quantile} yields $(X,h(\tau,X))\overset{d}{=}(X,W)$. The function $h$ may take
	values outside $S$, where $\varphi^{-1}$ is undefined. Fix $z_0\in\mathcal{Z}$ and set
	\begin{align*}
		\tilde h(u,x)=
		\begin{cases}
			h(u,x), & h(u,x)\in S,\\
			\varphi(z_0), & h(u,x)\notin S.
		\end{cases}
	\end{align*}
	The set $N=\{(u,x): h(u,x)\notin S\}$ is Borel because $h$ is Borel and $S$ is Borel, so
	$\tilde h$ is Borel and takes values in $S$. Moreover,
	$\mathbb{P}((\tau,X)\in N)=\mathbb{P}(h(\tau,X)\notin S)=\mathbb{P}(W\notin S)=0$, so
	$\tilde h(\tau,X)=h(\tau,X)$ almost surely and $(X,\tilde h(\tau,X))\overset{d}{=}(X,W)$.
	
	\emph{Step 3 (the generator).} Define
	\begin{align}\label{eq:generator}
		f(\epsilon,t,x)=\varphi^{-1}\big(\tilde h(\tau(\epsilon,t),x)\big),
		\qquad (\epsilon,t,x)\in\mathbb{R}^m\times[0,1]\times\mathcal{X},
	\end{align}
	where $\tau$ is extended to $t=1$ by the same formula. As a composition of Borel maps, $f$ is a
	Borel function from $\mathbb{R}^m\times[0,1]\times\mathcal{X}$ to $\mathcal{Z}$. Let
	$A\subseteq\mathcal{X}$ and $C\subseteq\mathcal{Z}$ be Borel. Since $\varphi$ is a bijection
	from $\mathcal{Z}$ onto $S$ and $\tilde h$ takes values in $S$, we have
	$\varphi^{-1}(\tilde h)\in C$ if and only if $\tilde h\in\varphi(C)$, where
	$\varphi(C)=(\varphi^{-1})^{-1}(C)$ is a Borel subset of $S$ because $\varphi^{-1}$ is Borel.
	Therefore
	\begin{align*}
		\mathbb{P}\big(X\in A,\,f(\epsilon,t,X)\in C\big)
		&=\mathbb{P}\big(X\in A,\,\tilde h(\tau,X)\in\varphi(C)\big)
		=\mathbb{P}\big(X\in A,\,W\in\varphi(C)\big)\\
		&=\mathbb{P}\big(X\in A,\,\varphi(Z)\in\varphi(C)\big)
		=\mathbb{P}(X\in A,\,Z\in C),
	\end{align*}
	where the last equality uses the injectivity of $\varphi$. As in the proof of
	Lemma~\ref{lem:quantile}, equality on measurable rectangles implies that $(X,Z)$ and
	$(X,f(\epsilon,t,X))$ have the same distribution. In particular, for $P_X$-almost every $x$, the
	law of $f(\epsilon,t,x)$ is the conditional law of $Z$ given $X=x$, so $f(\cdot,\cdot,x)$ is a
	conditional generator for this law.
\end{proof}

The construction uses only $x$ and the scalar $\tau(\epsilon,t)$, and works for every $m\ge1$.
Both auxiliary variables enter $\tau$, although the resulting generator can ignore them for
degenerate conditional laws. The representation is not unique: measure-preserving transformations
of the auxiliary variables give other valid generators. This non-uniqueness does not establish
universality of the neural architecture in Section~\ref{sec:model}.
\section{Proof of Theorem~\ref{thm:beta-flow}}

\begin{proof}
	Write $x^*_i=x(\kappa_i)$, $w^*_i=w(\kappa_i)$, $\delta x_i=\|x_i-x^*_i\|$,
	$\delta w_i=\|w_i-w^*_i\|$ and $W_i=\max_{j\le i}\delta w_j$. Since $\kappa_0=0$,
	$x^*_0=F_0(\epsilon)=x_0$ and $w^*_0=w_0$, so $\delta x_0=\delta w_0=0$. Because
	$w^*_i-w^*_{i-1}=\beta\int_{\kappa_{i-1}}^{\kappa_i}x\,\mathrm d\kappa$, Eq.~(\ref{eq:w-scheme}) gives
	$\delta w_i\le\delta w_{i-1}+|\beta|\Delta\kappa_i\bigl(\delta x_{i-1}+\tfrac12Kh\bigr)$. Comparing
	$x_i$ with $x^*_i=F_i(w^*_i+(1-\beta)\kappa_ix^*_i)$,
	\[
	\delta x_i\le\ell\,\delta w_i+q\,\|x_{i-1}-x^*_i\|\le\ell\,\delta w_i+q\,\delta x_{i-1}+q\,\omega .
	\]
	Unrolling from $\delta x_0=0$ gives $\delta x_i\le\frac{1-q^i}{1-q}(\ell W_i+q\omega)$. Inserting
	this into the $w$ recursion yields
	$W_i\le(1+L\Delta\kappa_i)W_{i-1}+|\beta|\Delta\kappa_i\bigl(\tfrac12Kh+q\omega/(1-q)\bigr)$, hence
	$W_i\le|\beta|\bigl(\tfrac12Kh+q\omega/(1-q)\bigr)\kappa_ie^{L\kappa_i}$. Combining the two bounds
	proves Eq.~(\ref{eq:beta-flow-bound}).
\end{proof}

\section{Proof of Corollary~\ref{cor:fixed-point}}

\begin{proof}
	At $\beta=0$, Eq.~(\ref{eq:beta-ode}) gives $w\equiv\epsilon$ and
	$x(\kappa_i)=F_i(\epsilon+\kappa_ix(\kappa_i))=\Phi_{t_i}(x(\kappa_i))$, so $x(\kappa_i)=x^*(t_i)$.
	The $\beta$-term of Eq.~(\ref{eq:beta-flow-bound}) vanishes, $q=\bar\rho$, and
	$\omega\le Kh$.
\end{proof}

\section{Proof of Theorem~\ref{thm:algorithm-bound}}

\begin{proof}
	By the discrete defect identity above,
	$\bar u_i=\bar u_{i-1}+\Delta\kappa_iF_{i-1}(\bar u_{i-1})+d_i$. With
	$\delta_i=\|\bar u_i-\bar u^*_i\|$ and $\delta_0=0$,
	\[
	\delta_i\le \delta_{i-1}+\Delta\kappa_i\bigl(\ell_{i-1}\delta_{i-1}+\eta_{i-1}\bigr)+\tau_i+\|d_i\|,
	\]
	which unrolls to $\delta_v\le E_v+|1-\beta|\sum_{i\ge2}\Gamma_{i,v}
	\kappa_{i-1}\|x_{i-1}-x_{i-2}\|$. The probability-flow ODE preserves marginals, so
	$b_{t_v}\bar u^*_v\sim\operatorname{Law}(X_{t_v})$; gluing $X$ through the conditional law of $X$
	given $X_{t_v}$ yields $X\sim P_X$ with
	$\mathbb{E}\|x_v-X\|\le\ell_v\,\mathbb{E}\delta_v+\mathbb{E}\eta_v+\mathbb{E}\|m_{t_v}(X_{t_v})-X\|$.
	The coupling definition of $W_1$ completes the proof.
\end{proof}

\section{Gaussian case}
\label{app:proofs10}
\begin{proposition}[Gaussian data]
	Let $X\sim\mathcal{N}(\mu,\sigma^2I_m)$ with $\sigma>0$ and $H_t=m_t$, so that
	$F_\kappa(\bar u)=\mu+\frac{\sigma^2\kappa}{1+\sigma^2\kappa^2}(\bar u-\kappa\mu)$.
	\begin{enumerate}
		\item[(i)] While $1+\beta\sigma^2\kappa^2>0$, Eq.~(\ref{eq:beta-ode}) has the solution
		\begin{align}
			x(\kappa)=\mu+\frac{\sigma^2\kappa}{\sqrt{1+\beta\sigma^2\kappa^2}}\,\epsilon,\nonumber\\
			\operatorname{Law}\bigl(x(\kappa)\bigr)=\mathcal{N}\Bigl(\mu,
			\frac{\sigma^4\kappa^2}{1+\beta\sigma^2\kappa^2}I_m\Bigr).
		\end{align}
		For $\beta<0$ the solution blows up at $\kappa=(\sigma\sqrt{-\beta})^{-1}$.
		\item[(ii)] $\operatorname{Law}(m_t(X_t))=\mathcal{N}\bigl(\mu,\frac{\sigma^4\kappa^2}{1+\sigma^2\kappa^2}I_m\bigr)$,
		which equals Eq.~(\ref{eq:gauss-beta}) for $\kappa>0$ if and only if $\beta=1$. For $\beta>0$,
		$\operatorname{Law}(x(\kappa))\to\mathcal{N}(\mu,\sigma^2\beta^{-1}I_m)$ as $\kappa\to\infty$, so
		the limiting error is $W_2=\sqrt m\,\sigma\,|\beta^{-1/2}-1|$; for $\beta=0$ the variance grows as
		$\sigma^4\kappa^2$.
		\item[(iii)] The lag factor of the Picard step  is
		$|1-\beta|\sigma^2\kappa_i^2/(1+\sigma^2\kappa_i^2)$. It is below one on every grid if and only if
		$\beta\in[0,2]$; for $\beta>2$ it exceeds one once $\kappa_i>(\sigma\sqrt{\beta-2})^{-1}$.
	\end{enumerate}
\end{proposition}

\begin{proof}
	Set $\tilde w=w-\beta\kappa\mu$ and $\tilde x=x-\mu$. Then
	$\mathrm d\tilde w/\mathrm d\kappa=\beta\tilde x$ and the implicit relation becomes
	$\tilde x=\frac{\sigma^2\kappa}{1+\sigma^2\kappa^2}\bigl(\tilde w+(1-\beta)\kappa\tilde x\bigr)$,
	whose solution is $\tilde x=\sigma^2\kappa\tilde w/(1+\beta\sigma^2\kappa^2)$. Hence
	$\mathrm d\tilde w/\mathrm d\kappa=\beta\sigma^2\kappa\tilde w/(1+\beta\sigma^2\kappa^2)$ with
	$\tilde w(0)=\epsilon$, so $\tilde w=\epsilon\sqrt{1+\beta\sigma^2\kappa^2}$, which gives (i).
	For (ii), $\operatorname{Var}(X\mid X_t)=\sigma^2/(1+\sigma^2\kappa^2)$ and
	$\operatorname{Cov}(m_t(X_t))=\sigma^2I_m-\operatorname{Cov}(X\mid X_t)$; the $W_2$ distance
	between isotropic Gaussians with equal means is $\sqrt m$ times the difference of their standard
	deviations. Part (iii) follows from $\|\nabla F_\kappa\|=\sigma^2\kappa/(1+\sigma^2\kappa^2)$.
\end{proof}

Thus $\beta$ acts as an inverse temperature in the large-$\kappa$ limit: $\beta\in(0,1)$
over-disperses, $\beta>1$ contracts toward the mean, and only $\beta=1$ reproduces the target
marginals. 

\section{Proof of the loss-independent parameterization proposition}
\label{app:param-proof}
\begin{proof}
(i) From $X_t=a_tX+b_t\epsilon$,
$(X-c_{\mathrm{skip}}X_t)/c_{\mathrm{out}}=p_tX+r_t\epsilon$ with $(p_t,r_t)$ as in
Eq.~(\ref{eq:app-pr}). Using $\bar a_tb_t=\bar b_ta_t$,
\[
\Delta_t=\bar a_tr_t-\bar b_tp_t
=-\frac{1}{c_{\mathrm{out}}}\bigl(\bar a_tc_{\mathrm{skip}}b_t+\bar b_t-\bar b_tc_{\mathrm{skip}}a_t\bigr)
=-\frac{\bar b_t}{c_{\mathrm{out}}}.
\]
The first block row of Eq.~(\ref{eq:app-two-channel}) applied to $(y_t,G_\theta)$ gives
\[
\widehat X_\theta=\frac{r_ty_t-\bar b_tG_\theta}{\Delta_t}
=\frac{c_{\mathrm{skip}}b_t}{\bar b_t}\,y_t+c_{\mathrm{out}}G_\theta
=c_{\mathrm{skip}}X_t+c_{\mathrm{out}}G_\theta ,
\]
since $b_ty_t/\bar b_t=X_t$. The second block row gives
$\widehat\epsilon_\theta=(\bar a_tG_\theta-p_ty_t)/\Delta_t$, which after substituting $p_t$ and
$\Delta_t$ equals $(X_t-a_t\widehat X_\theta)/b_t$; thus the recovered pair always satisfies
$X_t=a_t\widehat X_\theta+b_t\widehat\epsilon_\theta$. Solving the same relations for
$(c_{\mathrm{skip}},c_{\mathrm{out}})$ gives $c_{\mathrm{out}}=-\bar b_t/\Delta_t$ and
$c_{\mathrm{skip}}=-r_tc_{\mathrm{out}}/b_t=r_t/(\Delta_tc_t)$.

(ii) Substitute each $(c_{\mathrm{skip}},c_{\mathrm{out}})$ of
Eq.~(\ref{eq:app-four-targets}) into Eq.~(\ref{eq:app-pr}). For $v$-prediction,
$1-c_{\mathrm{skip}}a_t=b_t^2/c_t^2$, so $p_t=-\bar b_t$ and $r_t=\bar a_t$. Orthogonality of $A_t$
requires the second row to be a unit vector orthogonal to $(\bar a_t,\bar b_t)$, that is,
$(p_t,r_t)=\pm(-\bar b_t,\bar a_t)$; the sign with $\Delta_t>0$ is $v$-prediction.

(iii) Subtracting $A_t(\widehat X_\theta,\widehat\epsilon_\theta)$ from $A_t(X,\epsilon)$ gives
$(0,\,Y_t^{(2)}-G_\theta)$. Applying $A_t^{-1}$ from Eq.~(\ref{eq:app-two-channel}) yields
$X-\widehat X_\theta=-(\bar b_t/\Delta_t)(Y_t^{(2)}-G_\theta)$ and
$\epsilon-\widehat\epsilon_\theta=(\bar a_t/\Delta_t)(Y_t^{(2)}-G_\theta)$; inserting
$c_{\mathrm{out}}=-\bar b_t/\Delta_t$ proves Eq.~(\ref{eq:app-two-channel-error}). Since
$G_\theta\mapsto\widehat X_\theta$ is an affine bijection for $c_{\mathrm{out}}\ne0$, the function
classes of unrestricted measurable outputs correspond one-to-one, and so do the minimizers of
the reconstruction risk. This argument does not preserve a latent regularizer unless the
latent representation is also held fixed.
\end{proof}
\section{Additional Experiments and Implementation Details}
\label{app:extra}
All experiments are run on an NVIDIA
GeForce RTX 5090 GPU.

On CIFAR-10, we use a U-Net from the repository \url{https://github.com/lucidrains/denoising-diffusion-pytorch}
with the following settings: model channels $=128$, dimension multipliers $=(1, 2, 4, 8, 1)$, batch
size $=128$, dropout $=0$, attention dimension per head $=32$, and attention heads $=4$. For the
PCA-based linear autoencoder, the latent dimension is set to 100. The Adam optimizer \citep{kingma2015adam} is
used for training TAWAEs with a constant learning rate of $10^{-4}$ and no weight decay. Training our
TAWAEs takes approximately one week.

On MNIST, we adopt the same U-Net with model channels $=128$, dimension multipliers $=(1, 2, 4, 8,
1)$, batch size $=128$, dropout $=0$, attention dimension per head $=32$, and attention heads $=4$.
For the PCA-based linear autoencoder, the latent dimension is set to 100. We train with Adam using a constant
learning rate of $10^{-4}$ and no weight decay. All images are resized to a resolution of $32 \times
32 \times 1$.

On CelebA-64, we adopt the same U-Net implementation with model channels $=128$, dimension multipliers
$=(1, 2, 4, 8, 1)$, batch size $=64$, dropout $=0$, attention dimension per head $=32$, and attention
heads $=4$. For the PCA-based linear autoencoder, the latent dimension is set to 500. We optimize TAWAEs using
Adam with a fixed learning rate of $10^{-5}$ and no weight decay. The training process takes
approximately two weeks.

Waterbirds is a binary classification dataset built by overlaying bird images from Caltech-UCSD
Birds-200-2011 \citep{wah2011caltech} onto background scenes from Places \citep{zhou2018places}; the
task is to distinguish landbirds from waterbirds, where the background acts as a spurious correlation.
CelebA contains over 200,000 celebrity face images, and the objective is to predict hair color with
gender as a correlated attribute. FMoW, which we take from the WILDS version of the dataset, consists
of $224\times224$ satellite images captured between 2002 and 2018, with geographical regions as domain
attributes; we report the worst-performing region across Africa, the Americas, Oceania, Asia and
Europe. We use the official splits from prior work \citep{pmlr-v177-idrissi22a}, and CelebA and FMoW are included in the WILDS benchmark, while Waterbirds is a separate subpopulation-shift benchmark discussed alongside it \citep{pmlr-v139-koh21a}.

For the distribution shift experiments, we employ DINOv3 \citep{oni2026dinov} to extract image
features. We adopt the same U-Net implementation with model channels $=128$, dimension multipliers
$=(1, 2, 4, 8, 1)$, batch size $=128$, dropout $=0$, attention dimension per head $=32$, and attention
heads $=4$. For the PCA-based linear autoencoder, the latent dimension is set to 100. Our models are optimized
using Adam with a fixed learning rate of $1\times 10^{-4}$ and no weight decay. Training the
classifiers to convergence takes approximately one week.

A bottleneck layer is adopted across all experiments, determined by the last value of the dimension
multipliers $(1, 2, 4, 8, 1)$. Apart from the PCA-based linear autoencoder, we also evaluate, for the time-invariant branch,
variants built upon the fast Fourier transform (FFT) and the inverse FFT (IFFT) on CIFAR-10, where
learnable adaptive filters are introduced for image processing. Figure~\ref{fig:fftframe} illustrates
the architecture of this variant. It achieves a best FID of 4.92, which is worse than the 3.56 obtained
by the PCA-based linear autoencoder.

We also perform experiments on CIFAR-10 with different transport costs, summarized in
Table~\ref{tab:metric}. The choice of cost affects the quality of generated samples, and the
pseudo-Huber loss gives the best results, although this comparison alone does not establish whether outlier robustness explains the improvement
\citep{pmlr-v202-song23a,song2024improved}. We additionally perform experiments on MNIST to explore
the effect of the time-variant and time-invariant branches. When only the time-invariant branch is
used, the FID is 30.12; when only the time-variant branch is used, the FID is 10.12. Combining both
branches, which yields the FID of 2.94 reported in Table~\ref{tab:celeba-mnist}, improves FID relative to either branch alone in this experiment.
%
%
%
\begin{figure}[htb]

	\centering
	\begin{tikzpicture}[
		font=\small,
		box/.style   = {draw, rounded corners=2pt, minimum height=6.5mm,
			minimum width=11mm, align=center, inner sep=2.5pt},
		io/.style    = {box, fill=black!3, font=\footnotesize},
		op/.style    = {box, fill=blue!6},
		net/.style   = {box, fill=orange!10},
		mul/.style   = {draw, circle, fill=blue!6, inner sep=0pt,
			minimum size=5.2mm},
		lat/.style   = {font=\footnotesize, inner sep=1pt},
		loss/.style  = {draw, dashed, rounded corners=2pt, align=center,
			font=\footnotesize, inner sep=3pt},
		flow/.style  = {-{Latex[length=1.6mm]}, thick},
		tap/.style   = {-{Latex[length=1.3mm]}, dashed, black!55},
		branch/.style= {font=\scriptsize\itshape, text=black!65},
		]
		
		\node[io] (eps) at (1.1,  1.5) {$\epsilon\sim\mathcal{N}(0,I_m)$};
		\node[io] (x)   at (-1.7,  0)   {$x$};
		\node[io] (t)   at (1.1, -1.5) {$t\sim\mathcal{U}(0,1)$};
		
		\node[box, fill=black!3] (mix) at (1.1, 0) {$x_t=(1-t)^s x + t^s U\epsilon$};
		
		\draw[flow] (eps) -- (mix);
		\draw[flow] (x)   -- (mix);
		\draw[flow] (t)   -- (mix);
		
		\coordinate (split) at (3.4, 0);
		\draw[thick] (mix.east) -- (split);
		
		\node[op]  (fft)  at (4.45, 1.5) {FFT};
		\node[mul] (prod) at (6.15, 1.5) {$\times$};
		\node[op]  (ifft) at (7.85, 1.5) {IFFT};
		
		\node[net] (filt) at (6.15, 2.7) {learnable filter\\$\Lambda_\theta$};
		
		\draw[flow] (split) |- (fft.west);
		\draw[flow] (fft)   -- (prod);
		\draw[flow] (prod)  -- (ifft);
		\draw[flow] (filt)  -- (prod);
		
		\node[branch, anchor=south] at (6.15, 3.25)
		{time-invariant branch: adaptive filtering in the frequency domain};
		
		\node[net] (unet) at (6.15, -1.5) {U-Net};
		\draw[flow] (split) |- (unet.west);
		
		\node[branch, anchor=north] at (6.15, -1.87)
		{time-variant branch: $f_2(x_t,t)$};
		
		\draw[tap] (t.south) -- (1.1,-2.45) -- (6.15,-2.45) -- (unet.south);
		
		\node[loss, fill=green!5] (mmd) at (6.15, 0) {$\lambda\,\mathrm{MMD}_k^2(Q_2,P_r)$};
		\draw[tap] (unet.north) -- (mmd.south) node[lat, midway, right] {$z_2$};
		
		\node[draw, circle, inner sep=0pt, minimum size=4.8mm] (sum) at (9.55, 0) {$+$};
		\draw[flow] (ifft.east) -| (sum.north);
		\draw[flow] (unet.east) -| (sum.south);
		
		\node[io] (xhat) at (10.7, 0) {$\hat{x}$};
		\draw[flow] (sum) -- (xhat);

		\node[loss, fill=green!5] (rec) at (10.7, -1.5)
		{transport cost\\$d(x,\hat{x})$};
		\draw[tap] (xhat) -- (rec);
		\draw[tap] (x.south) -- (-1.7,-3.15) -- (10.7,-3.15) -- (rec.south);
		
		\node[font=\footnotesize, anchor=north] at (4.7, -3.45)
		{$R_t(x,\epsilon)=g_1\big(f_1(x_t)\big)+g_2\big(f_2(x_t,t),t\big)$};
		
	\end{tikzpicture}
	\caption{The framework of the FFT/IFFT variant of TAWAEs. The time-invariant branch replaces the
		PCA-based linear autoencoder of Figure~\ref{fig:framework} with a learnable filter $\Lambda_\theta$
		that is multiplied elementwise with the spectrum of $x_t$, while the time-variant branch remains a
		U-Net conditioned on $t$. As in Figure~\ref{fig:framework}, the MMD penalty is applied to the
		time-variant latent code $z_2$. The reconstruction is
		$\hat{x}=R_t(x,\epsilon)=g_1(f_1(x_t))+g_2(f_2(x_t,t),t)$.}
	\label{fig:fftframe}
\end{figure}
\begin{table}[htbp]
	\caption{Effect of different transport costs on the CIFAR-10 dataset. The best FID is shown in bold.}
	\label{tab:metric}
	\centering
	\small
	\begin{tabular}{lcccc}
		\toprule
		Cost & Squared loss & $\ell_1$ norm & Cauchy loss & Pseudo-Huber loss \\
		\midrule
		FID & 6.57 & 5.27 & 4.50 & \textbf{3.56} \\
		\bottomrule
	\end{tabular}
\end{table}

\section{Additional Generated Samples}
\label{app:samples}

\begin{figure}[htb]
	\centering
	\includegraphics[width=0.62\textwidth]{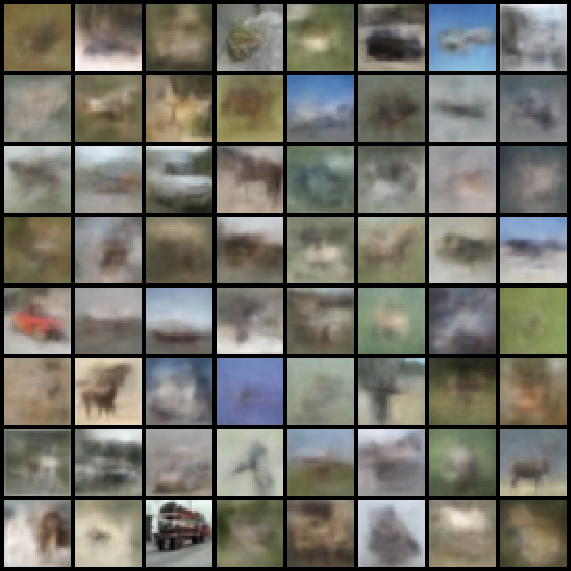}
	\caption{Generated samples after the 2nd sampling step on CIFAR-10.}
	\label{fig:c2}
\end{figure}

\begin{figure}[htb]
	\centering
	\includegraphics[width=0.62\textwidth]{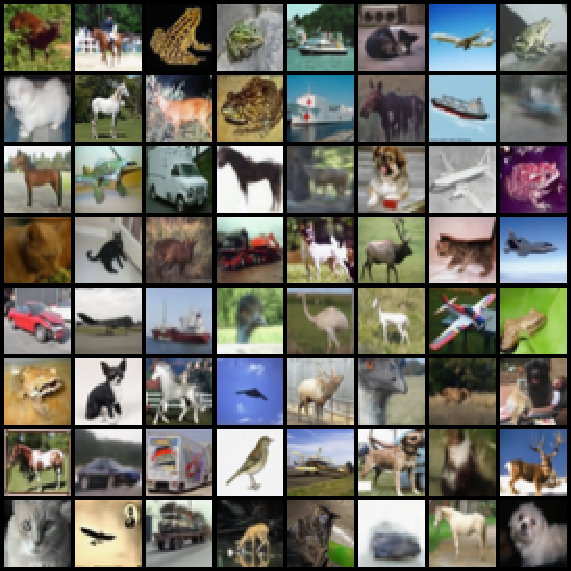}
	\caption{Generated samples after the 30th sampling step on CIFAR-10.}
	\label{fig:c30}
\end{figure}

\begin{figure}[htb]
	\centering
	\includegraphics[width=0.62\textwidth]{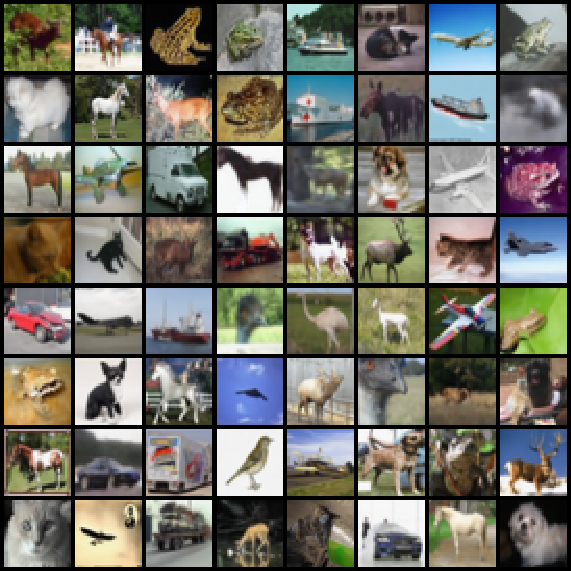}
	\caption{Generated samples after the 50th sampling step on CIFAR-10.}
	\label{fig:c50}
\end{figure}

\begin{figure}[htb]
	\centering
	\includegraphics[width=0.62\textwidth]{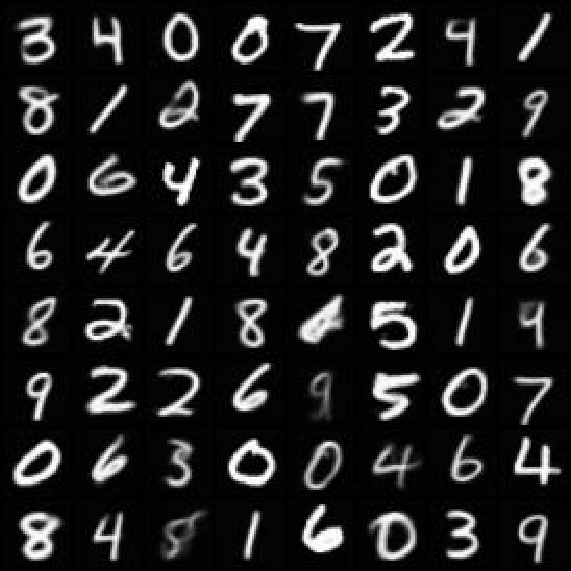}
	\caption{Generated samples after the 3rd sampling step on MNIST.}
	\label{fig:h3}
\end{figure}

\begin{figure}[htb]
	\centering
	\includegraphics[width=0.62\textwidth]{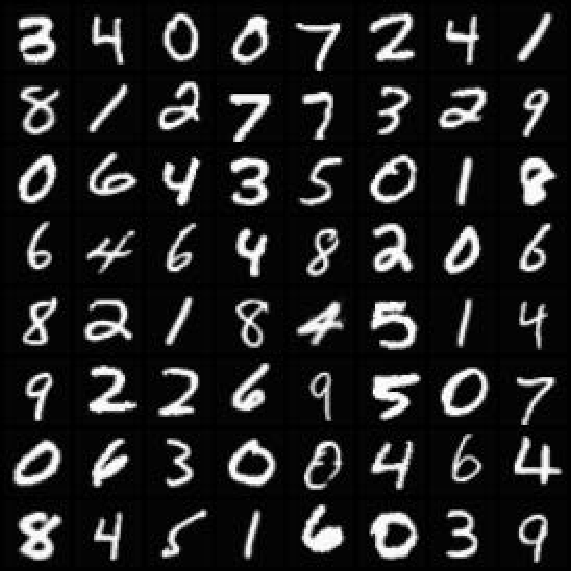}
	\caption{Generated samples after the 10th sampling step on MNIST.}
	\label{fig:h10}
\end{figure}

\begin{figure}[htb]
	\centering
	\includegraphics[width=0.62\textwidth]{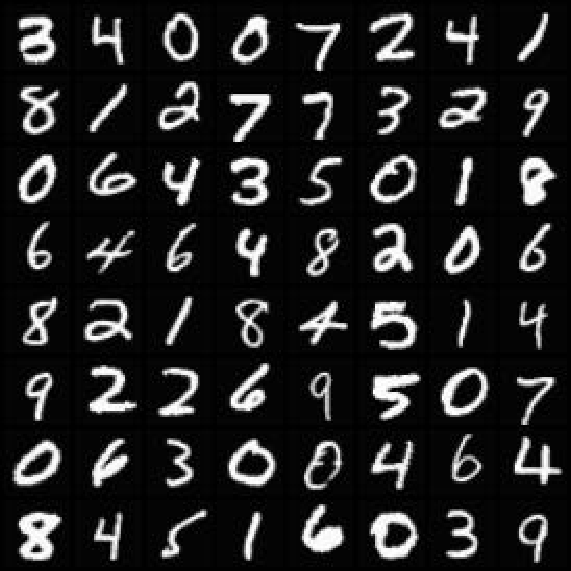}
	\caption{Generated samples after the 99th sampling step on MNIST.}
	\label{fig:h99}
\end{figure}

\begin{figure}[htb]
	\centering
	\includegraphics[width=0.7\textwidth]{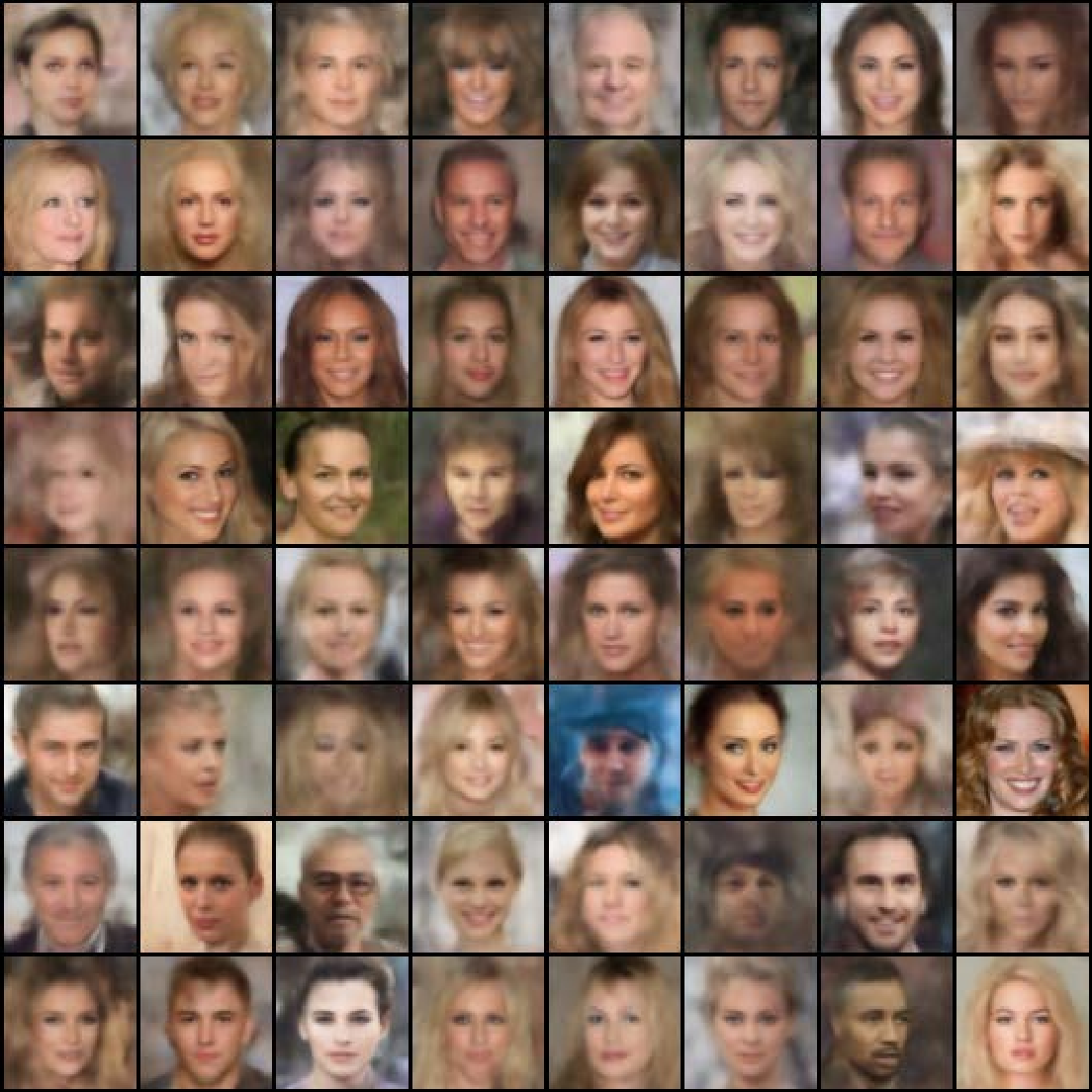}
	\caption{Generated samples after the 2nd sampling step on CelebA-64.}
	\label{fig:face2}
\end{figure}

\begin{figure}[htb]
	\centering
	\includegraphics[width=0.7\textwidth]{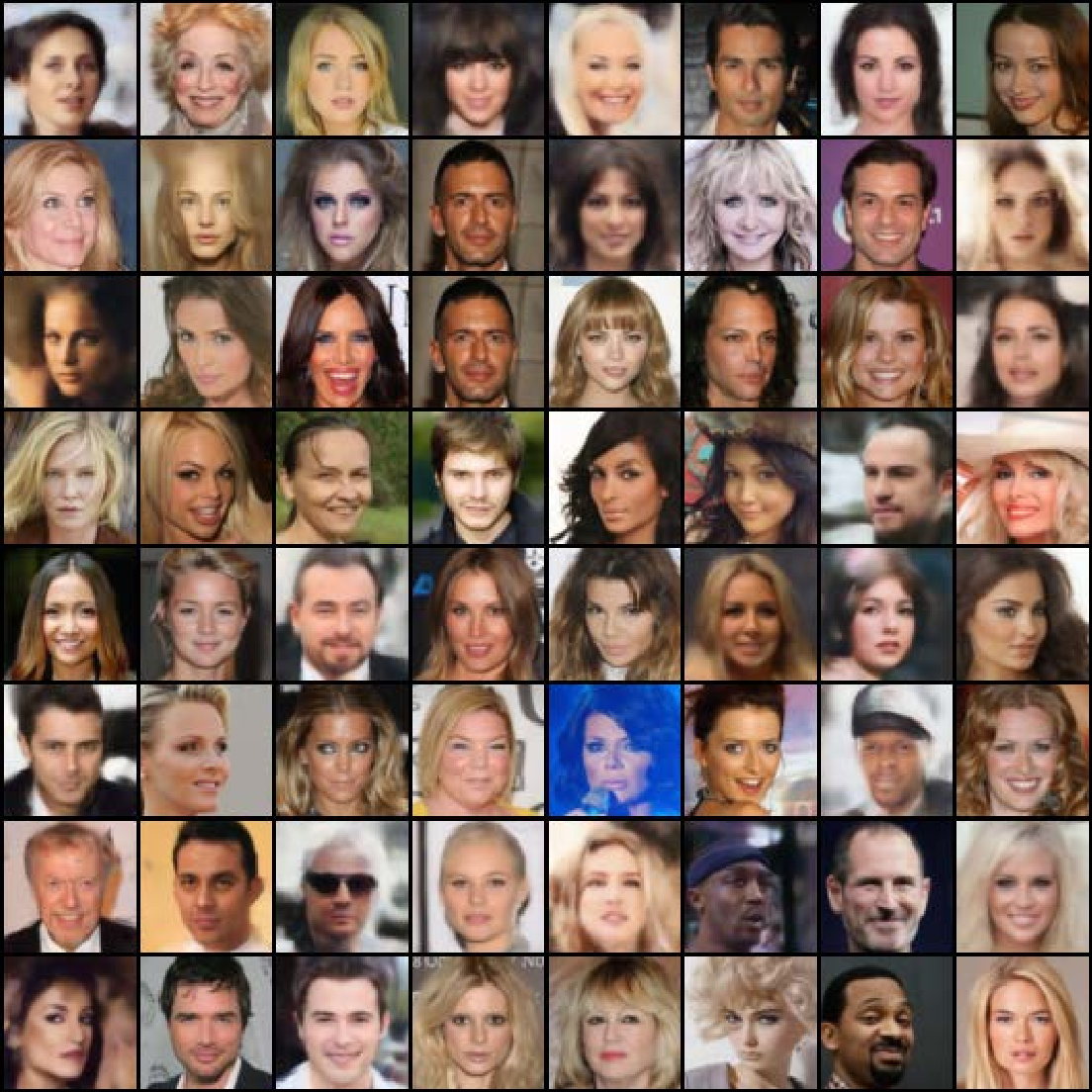}
	\caption{Generated samples after the 10th sampling step on CelebA-64.}
	\label{fig:face10}
\end{figure}

Figures~\ref{fig:c2}--\ref{fig:face10} show how sample quality evolves over the sampling steps of
the fixed-noise sampler ($\beta=0$ in Algorithm~\ref{alg:damped}) on CIFAR-10, MNIST and CelebA-64; the $i$th sampling step is
the $i$th iteration of the loop in Algorithm~\ref{alg:damped}, as in Figure~\ref{fig:samples}.
Early sampling steps produce coarse global
structure, while later sampling steps progressively sharpen local detail. The images in
Figures~\ref{fig:c50}, \ref{fig:h99} and \ref{fig:face10} are the ones reported in
Figure~\ref{fig:samples}.


\end{document}